\documentclass[10pt,twocolumn,letterpaper]{article}

\usepackage[pagenumbers]{cvpr} 

\usepackage{booktabs}

\definecolor{cvprblue}{rgb}{0.21,0.49,0.74}
\usepackage[pagebackref,breaklinks,colorlinks,allcolors=cvprblue]{hyperref}

\def\confName{CVPR}
\def\confYear{2027}

\usepackage{fancyhdr}
\definecolor{brandline}{HTML}{555555}
\fancypagestyle{firstpagebrand}{%
  \fancyhf{}
  \fancyhead[C]{%
    \makebox[\textwidth][s]{%
      \includegraphics[height=9mm]{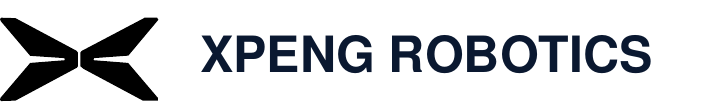}%
      \hfill
      \includegraphics[height=9mm]{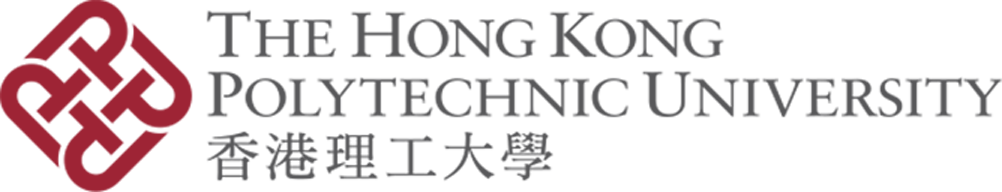}%
    }%
  }

  \fancyfoot[C]{\thepage}
  
}

\usepackage{array}
\usepackage{booktabs}
\usepackage{tabularx}
\usepackage{longtable}
\usepackage{xcolor}
\usepackage{colortbl}
\usepackage{amsmath,amssymb}
\usepackage{microtype}
\usepackage{enumitem}
\usepackage{algorithm}
\usepackage{algpseudocode}
\usepackage{caption}

\newcommand{\benchdashline}{%
  \noalign{%
    \vskip 2pt
    \hbox to \textwidth{%
      \leaders\hbox{\rule{2pt}{0.35pt}\kern 1.5pt}\hfill
    }%
    \vskip 2pt
  }%
}

\usepackage{listings}
\usepackage{xcolor}
\usepackage{booktabs}   
\lstdefinestyle{harnessprompt}{
  basicstyle=\scriptsize\ttfamily,
  columns=fullflexible,
  keepspaces=true,
  breaklines=true,
  breakatwhitespace=false,
  breakindent=1em,
  postbreak=\mbox{\textcolor{gray}{$\hookrightarrow$}\space},
  frame=single,
  rulecolor=\color{black!40},
  backgroundcolor=\color{black!3},
  xleftmargin=0.6em,
  xrightmargin=0.6em,
  framexleftmargin=0.4em,
  framexrightmargin=0.4em,
  aboveskip=0pt,
  belowskip=0pt,
  showstringspaces=false,
  upquote=true,
  literate={->}{{$\rightarrow$}}2,
}

\definecolor{ebline}{RGB}{200,200,200} 
\definecolor{vigilink}{HTML}{29485D}
\definecolor{vigilline}{HTML}{A6B8C5}
\definecolor{vigilgroup}{HTML}{F1F5F8}
\definecolor{vigilours}{HTML}{E5EFF6}

\usepackage{graphicx}
\usepackage{xcolor}

\newif\ifdynamicextension
\dynamicextensionfalse

\newcommand{\modelname}{\textsc{EviPilot}}

\title{
From Visual Questions to Execution: Learning Embodied Agents via Evidence-Grounded Agentic Post-Training
}

\author{Zhe Hu$^{1,2}$,  Rui Jiang$^{2}$, Ying Chen$^{2}$\footnotemark[1], Zhifeng Gu$^{1,2}$, Chunyu Sun$^{2}$, Weizhen Li$^{2}$, \\ Lei Yi$^{2}$, Wenwei Zhang$^{2}$, Jing Li$^{1}$\footnotemark[1], Yixiao Ge$^{2}$
\\[3pt]
  $^{1}$The Hong Kong Polytechnic University,
  $^{2}$  XPENG Robotics \\[4pt]
 {~\texttt{\url{https://xpeng-robotics.github.io/EviPilot}}}
  }

\begin{document}

\twocolumn[{%
  \renewcommand\twocolumn[1][]{#1}
  \maketitle

  \begin{center}
    \vspace{-2mm}

    \includegraphics[width=\textwidth]{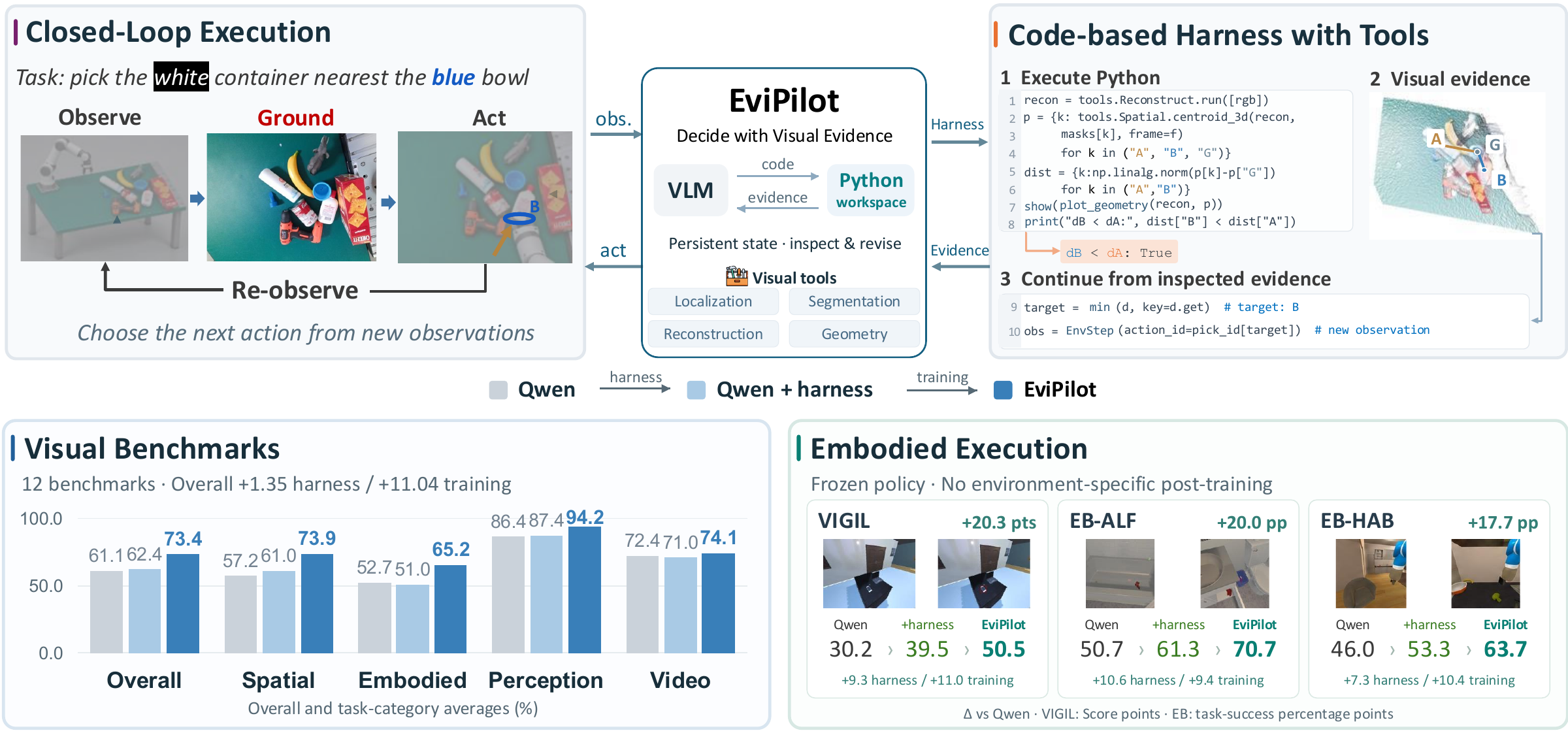}

    \vspace{-2mm}
    \captionof{figure}{%
    \textbf{EviPilot grounds embodied decisions in visual evidence}. Through a unified code-based harness, EviPilot composes visual tools in a persistent Python workspace, inspects returned evidence, and continues or revises its policy before acting and re-observing. Training on  static visual question answering improves evidence use across 12 visual benchmarks and transfers to closed-loop embodied execution without environment-specific post-training. 
    \textit{The code and execution example are illustrative}.
    }
    \label{fig:intro_sample}

  \end{center}
}]

\thispagestyle{firstpagebrand}

\begingroup
  \renewcommand{\thefootnote}{\fnsymbol{footnote}}
  \footnotetext[1]{Corresponding authors.}
\endgroup

\begin{abstract}
Embodied agents must acquire and interpret visual evidence to act reliably in changing environments. While perception and spatial tools can supply such evidence, effective use requires learning when to invoke them, how to combine their outputs, and how to respond to execution feedback. 
We introduce \modelname{}, a VLM trained through a unified code-based harness that connects visual reasoning and environment interaction. A persistent Python workspace enables the model to compose tools, compute over their outputs, and reuse intermediate results. Training combines cold-start supervised fine-tuning with agentic reinforcement learning guided by verifiable answer rewards. Visual inputs remain fixed during training, but reasoning is interactive: the model executes code, inspects feedback, and revises its computations. The resulting policy transfers to VIGIL and EmbodiedBench without simulator rollouts during post-training. Across 12 visual benchmarks and closed-loop embodied evaluations, \modelname{} improves results over the base VLM using the same harness. Trajectory analyses reveal task-dependent tool use, feedback-guided revision, and evidence acquisition from updated observations. Additional RL on VIGIL training tasks further improves performance. 
These results establish visual-question training as a practical route to learning evidence-use capabilities for embodied execution.

\end{abstract}  
\section{Introduction}
\label{sec:intro}

Reliable embodied agents must ground their decisions in the scenes they observe~\cite{huang2023voxposer}. Given the instruction ``move the white container closest to the blue bowl to a clear area of the tabletop,'' the agent must identify candidate objects, compare the spatial relationships, and determine a suitable placement location, as illustrated in Figure~\ref{fig:intro_sample}. As actions change the scene or viewpoint during execution, it must reassess the judgments using new observations~\cite{yang2025embodiedbench,chen2026done}.
These decisions can benefit from explicit \textit{visual evidence}~\cite{huang2023voxposer,hu2024visual,bhat2026probe}, including object locations, segmentation masks, reconstructed geometry, and computed spatial relationships.

\begin{table*}[t]
\centering
\caption{Comparison of reported 
interaction interfaces, training settings, and evaluation scope.
\modelname{} combines a stateful code-as-policy interface and evaluates closed-loop execution after post-training exclusively on static visual questions.}
\vspace{-3mm}
\label{tab:related-work-comparison}
\begingroup
\fontsize{8}{10}
\selectfont
\setlength{\tabcolsep}{2.5pt}
\renewcommand{\arraystretch}{1.13}
\newcommand{\cmphead}[1]{\textcolor{vigilink}{\textbf{#1}}}
\newcommand{\cmpyes}{\ensuremath{\checkmark}}
\newcommand{\cmpmixed}{\ensuremath{\circ}}
\newcommand{\cmpno}{\textcolor{black!35}{\textemdash}}
\newcommand{\cmpours}{\textcolor{vigilink}{\ensuremath{\boldsymbol{\checkmark}}}}
\newcommand{\cmplines}[2]{\shortstack[c]{#1\\#2}}
\begin{tabularx}{\textwidth}{@{}l
  >{\hsize=.90\hsize\centering\arraybackslash}X
  >{\hsize=.85\hsize\centering\arraybackslash}X
  >{\hsize=.85\hsize\centering\arraybackslash}X
  >{\hsize=.95\hsize\centering\arraybackslash}X
  >{\hsize=1.00\hsize\centering\arraybackslash}X
  >{\hsize=1.10\hsize\centering\arraybackslash}X
  >{\hsize=1.05\hsize\centering\arraybackslash}X
  >{\hsize=1.30\hsize\centering\arraybackslash}X@{}}
\toprule
& \multicolumn{3}{c}{\cmphead{Harness}}
& \multicolumn{2}{c}{\cmphead{Learning}}
& \multicolumn{2}{c}{\cmphead{Task coverage}}
& \cmphead{{Ability} {transfer}} \\
\cmidrule(lr){2-4}\cmidrule(lr){5-6}\cmidrule(lr){7-8}\cmidrule(l){9-9}
\textbf{Work}
& \cmplines{Code-as-}{policy}
& \cmplines{Persistent}{state}
& \cmplines{Geometry}{tools}
& \cmplines{Static QA}{RL}
& \cmplines{Environment}{RL}
& \cmplines{Static}{embodied QA}
& \cmplines{Closed-loop}{acting}
& QA-only transfer \\
\midrule
TIGeR~\cite{han2025tiger}
& \cmpmixed & \cmpno & \cmpyes & \cmpyes & \cmpno & \cmpyes & \cmpno & \cmpno \\
SpaceTools~\cite{chen2026spacetools}
& \cmpmixed & \cmpyes & \cmpyes & \cmpyes & \cmpno & \cmpyes & \cmpyes & \cmpno\textsuperscript{a} \\
pySpatial~\cite{luo2026pyspatial}
& \cmpyes & \cmpno & \cmpyes & \cmpno & \cmpno & \cmpyes & \cmpno & \cmpno \\
CaP-X~\cite{fu2026cap}\textsuperscript{b}
& \cmpyes & \cmpyes & \cmpyes & \cmpno & \cmpyes & \cmpno & \cmpyes & \cmpno \\
SpatialClaw~\cite{cho2026spatialclaw}
& \cmpyes & \cmpyes & \cmpyes & \cmpno & \cmpno & \cmpyes & \cmpno & \cmpno \\
Guava~\cite{liu2026guava}
& \cmpno & \cmpno & \cmpyes & \cmpno & \cmpyes & \cmpno & \cmpyes & \cmpno \\
RATs~\cite{zhang2026rats}
& \cmpyes & \cmpno & \cmpyes & \cmpno & \cmpno & \cmpno & \cmpyes & \cmpno \\
ASPIRE~\cite{lu2026aspire}
& \cmpyes & \cmpno & \cmpyes & \cmpno & \cmpno & \cmpno & \cmpyes & \cmpno \\
Harness VLA~\cite{zhang2026harnessvla}
& \cmpno & \cmpno & \cmpyes & \cmpno & \cmpno & \cmpno & \cmpyes & \cmpno \\
Show-Harness~\cite{chen2026show}
& \cmpno & \cmpno & \cmpno & \cmpno & \cmpno & \cmpno & \cmpyes & \cmpno \\
\midrule
\rowcolor{vigilours}
\textbf{\modelname{} (ours)}
& \cmpours & \cmpours & \cmpours & \cmpours & \cmpours & \cmpours & \cmpours & \cmpours\textsuperscript{c} \\
\bottomrule
\end{tabularx}
\par\vspace{3pt}
\begin{minipage}{\textwidth}
\fontsize{6.5}{5}\selectfont
\cmpyes: explicitly reported; \cmpno: not established under these definitions.
\textit{Code-as-policy}: executable programs are the primary interaction interface;
\cmpmixed: code execution is embedded in a tool-calling policy.
\textit{State}: runtime variables or tool outputs retained across agent turns,
not dialogue or skill memory.
\textit{Static QA}: questions with fixed visual inputs; its RL uses answer/tool rewards.
\textit{Environment RL}: policy updates from state-changing action rollouts and environment rewards.
\textsuperscript{a}\,SpaceTools includes mock-robot API demonstrations in SFT.
\textsuperscript{b}\,CaP-X covers the framework and CaP-RL variant.
\textsuperscript{c}\,\modelname{} includes both static-QA RL and additional
agentic RL (Section~\ref{sec:additional_dynamic_training}); QA-only transfer: closed-loop execution after static-QA-only post-training, without environment-action demonstrations or rollouts.
\end{minipage}
\endgroup
\vspace{-6mm}
\end{table*}

Existing approaches augment vision-language models (VLMs) with tools for acquiring and processing visual evidence~\cite{yan2026act}. 
Nevertheless, tool access alone does not ensure effective evidence use.
A VLM must determine what evidence is needed, compose appropriate operations to obtain and interpret it, and use execution feedback to assess whether the evidence is sufficient or further investigation is required. We refer to these choices as an \emph{evidence-use policy}. 
Previous studies have leveraged program-based approaches to support compositional visual reasoning~\cite{suris2023vipergpt,cho2026spatialclaw}, and employed reinforcement learning (RL) for active visual perception and geometric tool use~\cite{zheng2026deepeyes,han2025tiger}.  Recent work extends tool use to closed-loop robot manipulation through robot-API supervision~\cite{chen2026spacetools} or environment-based RL~\cite{fu2026cap}. Table~\ref{tab:related-work-comparison} summarizes these approaches in terms of their interaction interfaces, training settings, and evaluation scope. However, learning an evidence-use policy for different embodied environments poses two practical challenges: providing a consistent interface for evidence acquisition and computation, and obtaining training supervision without costly environment-specific action data collection or rollouts.

Building on these advances, we investigate whether evidence-use behaviors learned from visual questions can improve closed-loop execution without environment-action demonstrations or simulator rollouts during post-training. Our motivation is that visual question answering and embodied execution share local evidence-processing problems, such as locating a target, comparing object distances, or resolving a viewpoint-dependent relation~\cite{chen2026capek}. Questions with fixed visual inputs provide verifiable supervision for these problems without requiring state-changing environment interaction. Through a shared code-based interface, the model can acquire evidence, inspect feedback, and revise computations during both question answering and embodied execution. Transfer then requires applying these behaviors under changing observations and multi-step goals.

We introduce \modelname{}, an agentic VLM trained to acquire and use visual evidence through a unified code-based harness. Following the code-as-policy paradigm~\cite{liang2023code,wang2024executable}, the harness provides a persistent Python workspace for composing perception tools and computation, retaining intermediate results, and inspecting execution feedback.
Environment adapters additionally expose native actions and return updated observations, preserving the evidence-processing interface across both static visual QA and closed-loop execution.

To teach the model when and how to acquire and use visual evidence, we train \modelname{} on spatial and embodied visual questions, supplemented with general visual reasoning tasks. Cold-start supervised fine-tuning (SFT) uses answer-verified teacher trajectories, including recoverable errors and their corrections. Outcome-driven agentic RL then refines multi-turn interaction through live execution in the harness, using verifiable task outcomes. Tool use is optional, and visual inputs remain fixed within each training example. We subsequently deploy the trained model in closed-loop embodied environments to assess the ability transfer.

Evaluations on both static visual reasoning benchmarks and closed-loop tasks including VIGIL~\cite{chen2026done} and EmbodiedBench~\cite{yang2025embodiedbench} show improvements over the base VLM under the same harness, supporting gains beyond tool access alone. Our analyses of model trajectories also illustrate task-dependent tool selection, feedback-guided recovery, and evidence acquisition from updated observations. Additional RL on VIGIL dynamic training environments further increases its score, showing that environment interaction can complement the capabilities acquired from visual questions.
In summary, our contributions are threefold:
\begin{itemize}[leftmargin=*,itemsep=2pt,topsep=3pt]    
    \item We introduce a unified code-based harness that supports visual evidence acquisition, computation, and environment interaction through a persistent code workspace, providing a shared interface for visual QA and embodied execution.

    \item We develop \modelname{}, an agentic VLM trained through SFT and outcome-driven RL to acquire and use visual evidence on fixed-input questions. Evaluations on 12 visual benchmarks and trajectory analyses demonstrate improved reasoning and characterize its tool-use behaviors.
    
    \item We demonstrate ability transfer to closed-loop execution on VIGIL and EmbodiedBench without environment-specific post-training, outperforming the base VLM under the same harness.
    Further RL through interaction with VIGIL training environments yields additional gains.

\end{itemize}

\section{A Unified Code-Based Harness}
\label{sec:harness}

\begin{figure*}[t]
    \centering
    \includegraphics[width=\textwidth]{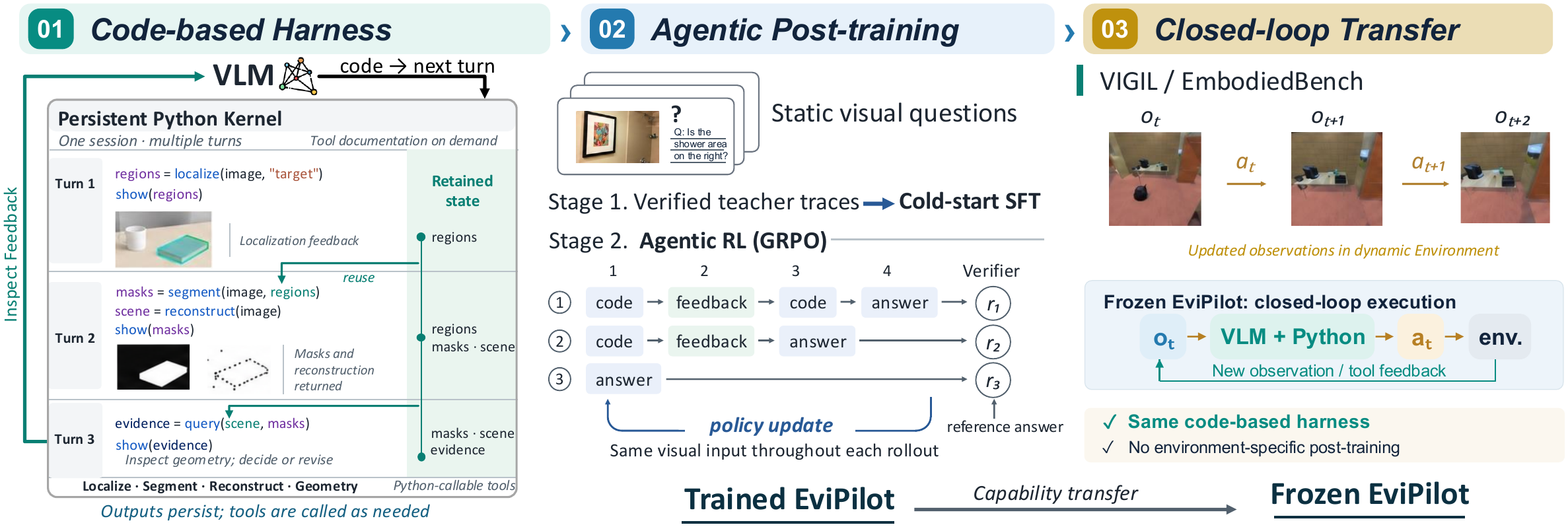}
    \vspace{-4mm}
    \caption{Overview of EviPilot. A unified code-based harness supports multi-turn tool use, feedback inspection, and intermediate-result reuse in a persistent Python kernel. Verified teacher trajectories provide cold-start SFT, followed by agentic RL through live tool interaction on fixed-input visual questions. The trained policy transfers to closed-loop execution with frozen parameters, using the same harness to acquire visual evidence and select actions under changing observations. The depicted examples are illustrative.
    }
    \label{fig:method_overview}
    \vspace{-3mm}
\end{figure*}

We design a unified code-based harness that exposes tool use and computation through a persistent Python kernel. The model can acquire visual evidence, compose task-specific computations, and revise its decisions using execution feedback. The same interaction mechanism is used during training and evaluation; environment adapters extend this interface with native actions and updated observations for closed-loop execution. Figure~\ref{fig:method_overview} illustrates the framework.

\subsection{Code-Based Tool Interaction}

Following the code-as-policy paradigm~\cite{liang2023code,fu2026cap}, the model interacts with the harness by submitting complete Python cells. Each cell can invoke tools for localization, segmentation, reconstruction, and geometric computation, and combine their outputs through variables, control flow, and numerical operations. For example, the model can segment candidate objects, associate their masks with reconstructed points, and compare their estimated distances to a reference object. Tool use is optional: the model may answer directly when the available evidence is sufficient.

Perception and reconstruction outputs are represented as structured Python objects with source-image and coordinate information. This allows the model to combine compatible outputs while distinguishing image coordinates, camera depth, and reconstructed 3D positions. Geometric computations retain the reconstruction's units and reference frame; absolute metric calibration is not assumed. 
The tool list is in Appendix~\ref{app:harness_details}.

\subsection{Persistent State and Execution Feedback}
Let $K_k$ denote the kernel state before code-execution turn $k$, initialized with the visual input and task metadata. Conditioned on its visible history $h_k$, the model generates a message $m_k=(r_k,c_k)$ containing optional reasoning $r_k$ and executable code $c_k$. The harness executes the code using the available tools $\mathcal T$:
\begin{equation}
    (K_{k+1},z_k)
    = \operatorname{EXEC}_{\mathcal H}(c_k,K_k;\mathcal T),
    \label{eq:exec}
\end{equation}
and appends the message and feedback to the history:
\begin{equation}
    h_{k+1}=h_k\mathbin{\Vert}(m_k,z_k).
    \label{eq:history}
\end{equation}

Intermediate objects remain in the kernel for subsequent use without repeated tool calls or full serialization into the model context. Feedback includes printed outputs, bounded object summaries, execution errors, and visualizations. Numerical results can be used immediately within a cell, and displayed images become available to the model after execution returns. Ordinary execution errors may leave results from earlier statements available for inspection and reuse.

The initial prompt provides concise tool summaries. On demand, a tool help function returns interface documentation and exposes selected fields of an existing object, using the same execution-feedback channel.

\subsection{Integration with Dynamic Environments}

For static questions, the visual input remains fixed during tool interaction. For embodied execution, adapters expose environment actions as additional Python-callable functions. Let $t$ index environment steps, separately from code-execution turns $k$. Given observation $o_t$, the model may perform several turns before issuing action $a_t$. The adapter executes the action under the environment's native semantics and returns the next observation and public feedback.

Kernel variables persist across environment steps, but earlier results remain associated with their original observations. The model needs to use the returned observation when reasoning about the updated scene. 
Episode termination follows the environment-specific protocol. Appendix~\ref{app:harness_details} provides tool and implementation details.

\section{Agentic Model Training}
\label{sec:training}

The harness provides access to visual evidence, while training teaches the model when to acquire it, how to combine tool outputs, and how to use the resulting evidence to solve a task. We train \modelname{} through SFT on teacher trajectories, followed by outcome-driven agentic RL. Both stages use the code-based harness described in Section~\ref{sec:harness}. We leverage Qwen3.6-35B-A3B~\cite{qwen36_35b_a3b} as our base model.

\subsection{Training Data}
\label{sec:training_data}

\begin{figure}[t]
    \centering
    \includegraphics[width=0.9\columnwidth]{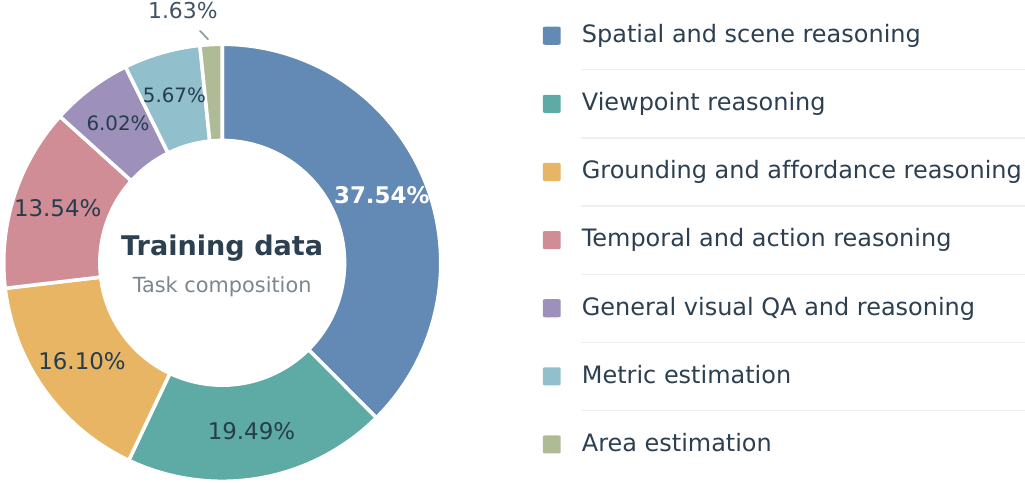}
    \vspace{-2mm}
    \caption{Training data composition by task family.}
    \vspace{-2mm}
    \label{fig:cs-input-composition}
\end{figure}

We construct a shared pool of visual questions covering spatial and embodied reasoning, complemented with general visual reasoning and visual mathematics. Samples are selected from SenseNova-SI~\cite{cai2026scaling}, MindCube~\cite{yin2025spatial}, SAT~\cite{ray2025satdynamicspatialaptitude}, VSI-590K~\cite{yang2026cambrian}, EmbSpatial~\cite{du2024embspatial}, SPAR~\cite{zhang2025from}, RoboPoint~\cite{yuan2024robopoint}, RoboRefIt~\cite{lu2023vl}, and robot affordance and grounding collections~\cite{chen2026capek}. 
We use the official training split of each source.
Tasks span spatial and scene understanding, viewpoint reasoning, metric and area estimation, temporal and action reasoning, and grounding and affordances. 
Each sample has fixed visual inputs, a question, and a reference answer.
Figure~\ref{fig:cs-input-composition} shows the task-family distribution of the shared pool. More Details are in  Appendix~\ref{app:training_data}.

\subsection{Stage 1: Cold-Start SFT}
\label{sec:cold_start}

We use Qwen3.8-Max~\cite{qiu2026design} to generate teacher trajectories through interaction with the harness using sampled questions from the dataset. Each trajectory contains reasoning, executable code, structured visual evidence returned by the tools, execution feedback, and a final answer. We retain complete trajectories with correct answers and exclude incomplete trajectories and infrastructure failures. Recoverable model errors are allowed when the teacher subsequently reaches a correct answer, preserving the failed attempts, feedback, and corrections in the training example. This yields approximately 24.4K accepted trajectories.

We fine-tune the base model using the trajectories. Supervision applies to assistant-generated tokens, including reasoning, code, and final answers. Instructions, visual inputs, and tool feedback serve as conditioning context and are masked from the loss. 
This stage directly supervises how the model acquires and uses visual evidence through demonstrated tool calls, evidence-conditioned reasoning, and feedback-guided revision, providing a foundation for subsequent exploration.

\subsection{Stage 2: Outcome-Driven Agentic RL}
\label{sec:agentic_rl}

In the second stage, we further train the policy with
GRPO~\cite{shao2024deepseekmath} on 16K questions sampled from the data pool. For each question, the policy generates a group of $G$ trajectories through live interaction with the harness. Within each trajectory, it conditions on accumulated textual and
visual feedback to generate code or a final answer. The policy may answer directly when additional tool use is unnecessary.

Starting from the supervised policy, agentic RL enables the model to explore alternative  trajectories and refine its evidence-use behavior through outcome rewards, without prescribing which evidence to acquire or how to use it.

\smallskip\noindent\textbf{Trajectory Reward.}
For a trajectory that terminates with a valid answer submission, we combine the task-specific answer score ($\mathcal V$) with a protocol-format reward:
\begin{equation}
    r_i
    = \mathcal V(\hat y_i,y)
      + \lambda_{\mathrm{fmt}}F_i,
    \label{eq:training_reward}
\end{equation}
where $F_i$ is the fraction of recorded assistant turns satisfying the interaction protocol. Both reward terms are zero when the trajectory does not terminate with a valid answer submission. Task rewards include partial credit when supported by the verifier. Protocol validity checks only whether the interaction follows the required format, independently of answer correctness.
We compute the group-relative advantage as
\begin{equation}
    A_i
    = \frac{r_i-\overline r}
           {\operatorname{std}(\{r_j\}_{j=1}^{G})+\epsilon},
    \label{eq:group_reward}
\end{equation}
where $\overline r$ is the mean reward within the group. This outcome-based signal trains the interaction policy without requiring an annotated optimal sequence of tool calls.

\smallskip\noindent\textbf{Discouraging Empty Execution.}
Trajectory-level rewards can assign positive credit to code turns that perform no computation or acquire no evidence (i.e., no-op). We therefore apply a conservative correction to successfully executed turns verified to contain only literal no-op operations:
\begin{equation}
    \widetilde A_{i,k}
    =
    \begin{cases}
        \min(A_i,0)-\lambda_{\mathrm{noop}},
        & \text{if turn $k$ is no-op},\\
        A_i, & \text{otherwise}.
    \end{cases}
    \label{eq:noop_advantage}
\end{equation}
The detector covers empty code, literal constants, and literal printings. 
It excludes assignments, imports, numerical computation, inspection of existing results, and visualization. 
This correction removes positive trajectory-level credit from verified no-op turns without penalizing valid computation that does not call a perception tool.
We optimize a clipped policy objective using $\widetilde A_{i,k}$ for the generated tokens, together with a KL penalty to the fixed reference policy. Tool outputs and visual observations are excluded from the policy loss.

\section{Experimental Setup}
\label{sec:experiments}

We evaluate \modelname{} in two settings: offline visual reasoning and closed-loop embodied execution in dynamic environment. The former measures whether the model can acquire and use visual evidence to answer questions; the latter tests whether this capability transfers to decisions made through repeated observation and interaction.

\subsection{Offline Visual Benchmarks}
\label{sec:static_setup}

Our evaluation covers 12 benchmarks across four task categories:
(1) \textbf{Spatial Reasoning} comprises VSI-Bench~\cite{yang2025thinking}, SPAR-Bench~\cite{zhang2025from},
MindCube-Tiny~\cite{yin2025spatial}, 3DSRBench~\cite{ma20253dsrbench}, BLINK~\cite{fu2024blink}, and OmniSpatial~\cite{jia2026omnispatial};
(2) \textbf{Embodied Reasoning} comprises ERQA~\cite{team2025gemini}, SAW-Bench~\cite{li2026saw},
and RoboSpatial-Home~\cite{song2025robospatial};
(3) \textbf{Visual Perception} is evaluated on VStarBench~\cite{wu2024v};
and (4) \textbf{General Video Understanding} is evaluated
on MVBench~\cite{li2024mvbench} and Video-MME~\cite{fu2025video}.
Together, these benchmarks assess spatial relationships, viewpoint-dependent reasoning, physical and action-related understanding, fine-grained visual evidence acquisition, and temporal understanding. More details are in Appendix~\ref{sec:app_eval_details}.

\begin{table*}[t]
\centering
\caption{Performance on offline benchmarks (\%). Direct GRPO is trained
without tool use. \textit{\textcolor{vigilink}{EviPilot harness}} indicates using our harness with tool use during inference.
Best scores in each column are bold.}
\vspace{-3mm}
\label{tab:static-benchmarks}
\begingroup
\fontsize{8}{10}\selectfont
\setlength{\tabcolsep}{1.2pt}
\renewcommand{\arraystretch}{1.32}
\setlength{\arrayrulewidth}{0.35pt}
\definecolor{benchink}{HTML}{355E46}      
\definecolor{benchline}{HTML}{91AA99}    
\definecolor{benchours}{HTML}{E8F2E9}     
\definecolor{benchablation}{HTML}{F5F8F4} 
\providecommand{\benchhead}[1]{}
\renewcommand{\benchhead}[1]{{\fontsize{6.5}{7.5}\selectfont\shortstack{#1}}}
\providecommand{\benchgroup}[1]{}
\renewcommand{\benchgroup}[1]{\textcolor{benchink}{\textbf{#1}}}
\begin{tabularx}{\textwidth}{@{}l*{13}{>{\centering\arraybackslash}X}@{}}
\toprule[0.8pt]
 & \multicolumn{6}{c}{\benchgroup{Spatial Reasoning}}
 & \multicolumn{3}{c}{\benchgroup{Embodied Reasoning}}
 & \benchgroup{\benchhead{Visual\\Perception}}
 & \multicolumn{2}{c}{\benchgroup{\benchhead{General Video\\Understanding}}}
 & \benchgroup{\benchhead{Overall}} \\
\cmidrule(lr){2-7}\cmidrule(lr){8-10}\cmidrule(lr){11-11}\cmidrule(lr){12-13}\cmidrule(l){14-14}
\benchgroup{Model / Configuration}
 & \benchhead{VSI-\\Bench}
 & \benchhead{SPAR-\\Bench}
 & \benchhead{Mind\\Cube}
 & \benchhead{3DSR\\Bench}
 & \benchhead{BLINK}
 & \benchhead{Omni\\Spatial}
 & \benchhead{ERQA}
 & \benchhead{SAW-\\Bench}
 & {\fontsize{5.5}{7.5}\selectfont\shortstack{RoboSpatial-\\Home}}
 & \benchhead{VStar\\Bench}
 & \benchhead{MV\\Bench}
 & \benchhead{Video-\\MME}
 & \benchgroup{Avg.} \\
\midrule[0.45pt]

MiMo-Embodied-7B & 50.27 & 45.47 & 35.62 & 61.16 & 60.07 & 42.73 & 41.50 & 34.67 & 58.11 & 76.96 & 59.42 & 66.19 & 52.68 \\
Embodied-R1.5 & 60.06 & 43.58 & 32.95 & 59.57 & 57.13 & 47.42 & 42.75 & 33.32 & 67.71 & 75.92 & 59.16 & 64.85 & 53.70 \\
RynnBrain1.1-9B & \textbf{69.55} & 52.25 & 74.95 & 60.25 & 62.18 & 43.05 & 45.25 & 34.86 & 50.10 & 81.15 & 64.74 & 63.48 & 58.48 \\
SpatialAxiom-35B-A3B & 65.73 & 53.51 & \textbf{88.95} & 69.38 & 68.96 & 52.64 & 45.25 & 35.30 & 60.99 & 80.10 & 62.55 & 67.89 & 62.60 \\
Qwen3.6-35B-A3B & 57.07 & 44.49 & 50.48 & 68.08 & 66.75 & 56.43 & 55.75 & 38.58 & 63.71 & 86.39 & 69.71 & 75.15 & 61.05 \\
Direct GRPO & 62.51 & 55.87 & 58.86 & 68.18 & 69.44 & 57.73 & 56.50 & 42.01 & \underline{68.94} & 90.58 & \underline{71.39} & \textbf{76.19} & 64.85 \\

\multicolumn{12}{l}{\textcolor{vigilink}{\textit{w/ EviPilot harness}}} \\

Qwen3.6-35B-A3B & 58.18 & 62.51 & 54.10 & 67.60 & 67.33 & 56.56 & 55.25 & 38.53 & 59.27 & 87.43 & 67.97 & 74.07 & 62.40 \\

Direct GRPO & 61.32 & 62.32 & 53.71 & 66.69 & 67.49 & 56.75 & 53.75 & 39.40 & 63.19 & 87.96 & 68.42 & 75.15 & 63.01 \\
\rowcolor{benchours}
\textbf{Ours} & \underline{69.45} & \textbf{71.00} & \underline{84.95} & \textbf{75.94} & \textbf{76.75} & \textbf{65.04} & \textbf{65.50} & \textbf{60.02} & \textbf{70.21} & \underline{94.24} & \textbf{72.08} & 76.15 & \textbf{73.44} \\
\rowcolor{benchablation}
\quad w/o RL & 63.85 & \underline{67.11} & 82.29 & \underline{75.68} & \underline{72.59} & \underline{63.80} & 58.50 & \underline{49.83} & 65.01 & \textbf{94.76} & 68.39 & 75.85 & \underline{69.81} \\
\rowcolor{benchablation}
\quad w/o SFT & 61.65 & 65.35 & 70.67 & 69.11 & 71.38 & 58.19 & \underline{59.00} & 40.56 & 65.32 & 91.62 & 69.76 & 74.07 & 66.39 \\
\bottomrule[0.8pt]
\end{tabularx}
\par\vspace{3pt}
\begin{minipage}{\textwidth}
\fontsize{6.5}{8}
\end{minipage}
\endgroup
\vspace{-6mm}
\end{table*}

\subsection{Closed-Loop Embodied Evaluation}
\label{sec:online_eval}

We evaluate embodied execution on VIGIL~\cite{chen2026done} and EmbodiedBench~\cite{yang2025embodiedbench}. 
For harness-based agents, we expose the environments through
Python-callable interfaces while preserving their native action semantics and success criteria. At each step, the model receives the task instruction, current visual observation, and history. It may perform multiple turns to acquire and compute visual evidence before executing an action. The resulting observation informs the next decision. 
Privileged simulator state, hidden goal predicates, and evaluator internals are not exposed to
the policy.

\smallskip\noindent\textbf{VIGIL} evaluates embodied reasoning in iTHOR and ProcTHOR. It contains
eight task families including four diagnostic probes (pixel grounding, distance approach, view search, state
verification) and four compositional tasks (approach-and-interact, search-and-interact, sequential manipulation, constraint resolving).  
We report the benchmark's composite \emph{Score}, world
completion rate ($W$), and benchmark success rate ($B$).
The composite Score combines success, progress, efficiency,
and compliance under the benchmark's scoring rules.
World completion evaluates whether the task-specific world
condition holds at episode closure; benchmark success
additionally requires a terminal report that satisfies the
task-specific reporting rule.

\smallskip\noindent\textbf{EmbodiedBench.}
We evaluate on EB-ALF and EB-HAB, using the first
50 episodes from each of six evaluation subsets: base,
common sense, complex instruction, spatial reasoning,
visual appearance, and long horizon. This yields 300 episodes per environment, with episode identities and ordering fixed across model configurations.
We use $500 \times 500$ visual observations and a maximum
budget of 30 environment actions per episode. Actions are
executed through the native environment interface, and task
success is determined by the environment evaluator.
We report success rates for each subset and their average
within each environment.

\subsection{Baselines and Comparisons}
\label{sec:baselines}

We compare \modelname{} with the base Qwen model and embodied VLMs, including MiMo-Embodied-7B~\cite{hao2025mimo}, RynnBrain1.1-9B~\cite{li2026rynnbrain}, Embodied-R1.5 8B~\cite{yuan2026embodied}, and SpatialAxiom-35B-A3B~\cite{spatialaxiom}. Our backbone activates  3B parameters in inference, comparable in scale to these embodied VLMs.
For offline benchmarks, we also evaluate \emph{Direct GRPO}, trained on the same data without tool use using RL, and test both Qwen and Direct GRPO with and without our harness. For embodied benchmarks, we compare baselines under the benchmark-native harness and evaluate Qwen and Direct GRPO under our harness. These comparisons assess harness access and training gains for overall performance.

\section{Results and Analysis}
\label{sec:res_and_analysis}

\subsection{Results on Offline Benchmarks}
\label{sec:benchmark_results}

\smallskip\noindent\textbf{Overall performance.}
As shown in Table~\ref{tab:static-benchmarks},
\modelname{} achieves the highest average score and
leads on most benchmarks, outperforming both the base Qwen model and Direct GRPO. It also outperforms the evaluated specialized embodied VLMs on average, demonstrating that targeted training  can produce competitive performance across diverse tasks. Moreover, providing the harness alone improves the base Qwen model marginally. In contrast, under the same harness, \modelname{} outperforms both models on every benchmark. These comparisons support the effectiveness of learning to use tools and their feedback, beyond simply providing tool access at inference.

\smallskip\noindent\textbf{Spatial and embodied reasoning.}
The strongest gains occur in spatial and embodied
reasoning tasks, where \modelname{} consistently improves
over Qwen and Direct GRPO and achieves the best
results on all evaluated embodied reasoning benchmarks.
This pattern aligns with the design of our harness: tools provide explicit evidence about objects, spatial relationships, and scene structure. Training the model to acquire and interpret this evidence offers a practical way to strengthen capabilities central to these tasks. Specialized baselines remain stronger on individual benchmarks, while our model achieves stronger aggregate performance across the evaluation suite.

\smallskip\noindent\textbf{Perception and video understanding.} On VStarBench, \modelname{} improves over both Qwen and Direct GRPO, although the SFT-only variant performs slightly better. The backbone's existing visual capabilities may already provide a strong foundation for this task, leaving less room for additional gains from RL. Video understanding is also maintained: our model achieves the best MVBench result and performs comparably to Direct GRPO on Video-MME. These results suggest that training focused on spatial and embodied evidence use preserves general video understanding, despite the harness being primarily designed for object-level and geometric analysis.

\smallskip\noindent\textbf{Effectiveness of the training pipeline.} 
Under the same harness, the full model outperforms both the SFT-only and RL-only variants on average, supporting the complementary roles of trajectory supervision and outcome-driven optimization. The weaker performance without cold-start SFT suggests that learning effective tool use directly from outcome rewards is challenging: such rewards evaluate the final answer but provide limited guidance on which tools to select, how to invoke them, and how to interpret their outputs. Cold-start trajectories provide examples of these behaviors, giving subsequent RL a foundation for refining evidence acquisition and use. The improvement over the SFT-only variant further supports the value of outcome-driven optimization to refine the interaction policy beyond supervised imitation.

\begin{figure*}[t]
\centering
\begin{minipage}[t]{0.5\textwidth}
\vspace{0pt}
\label{tab:embodied_overall}
\begingroup
\definecolor{embink}{HTML}{29485D}
\definecolor{embgroup}{HTML}{F1F5F8}
\definecolor{embours}{HTML}{E5EFF6}
\fontsize{7}{6.5}\selectfont
\setlength{\tabcolsep}{1.6pt}
\renewcommand{\arraystretch}{1.48}
\newcommand{\embpair}[2]{\mbox{#1\textcolor{black!45}{/}#2}}
\begin{tabularx}{\linewidth}{@{}l
 >{\hsize=.65\hsize\centering\arraybackslash}X
 >{\hsize=1.45\hsize\centering\arraybackslash}X
 >{\hsize=1.45\hsize\centering\arraybackslash}X
 >{\hsize=.7\hsize\centering\arraybackslash}X
 >{\hsize=.75\hsize\centering\arraybackslash}X@{}}
\toprule
 & \multicolumn{3}{c}{\textcolor{embink}{\textbf{VIGIL}}}
 & \multicolumn{2}{c}{\textcolor{embink}{\textbf{Embodied.}}} \\
\cmidrule(lr){2-4}\cmidrule(l){5-6}
\textbf{Model} & Score & \shortstack{Diagnostic. $W/B$}
 & \shortstack{Composit. $W/B$} & \shortstack{EB-ALF} & \shortstack{EB-HAB} \\
\midrule
Embodied-R1.5 & 31.7 & \embpair{60.0}{56.6} & \embpair{6.8}{6.8} & 14.7 & 21.7 \\
RynnBrain1.1-9B & 29.1 & \embpair{63.2}{43.8} & \embpair{5.4}{3.0} & 35.3 & 44.7 \\
Qwen3.6-35B-A3B & 30.2 & \embpair{57.6}{48.6} & \embpair{17.2}{9.0} & 50.7 & 46.0 \\

\multicolumn{6}{l}{\textcolor{embink}{\textit{w/ EviPilot harness}}} \\

Qwen3.6-35B-A3B
 & 39.5
 & \embpair{64.4}{59.4}
 & \embpair{17.8}{14.0}
 & 61.3 & 53.3 \\

Direct GRPO
 & 38.5
 & \embpair{62.8}{57.8}
 & \embpair{17.2}{13.2}
 & 60.3 & 58.0 \\

\rowcolor{embours}
\textcolor{embink}{\textbf{Ours}}
 & \textbf{50.5$^{\dagger}$}
 & \embpair{\underline{73.4$^{\dagger}$}}{\textbf{71.0}$^{\dagger}$}
 & \embpair{\textbf{30.6}$^{\dagger}$}{\textbf{28.0}$^{\dagger}$}
 & \textbf{70.7}$^{\dagger}$
 & \textbf{63.7}$^{\dagger}$ \\

\rowcolor{embours!50}
\quad w/o RL
 & \underline{49.5}$^{\dagger}$
 & \embpair{\textbf{75.2}$^{\dagger}$}{\underline{70.2}$^{\dagger}$}
 & \embpair{\underline{28.0}$^{\dagger}$}{\underline{24.6}}
 & 65.0 & 55.7 \\

\rowcolor{embours!50}
\quad w/o SFT
 & 39.2
 & \embpair{64.2}{59.2}
 & \embpair{16.4}{13.6}
 & \underline{66.3} & \underline{59.3} \\

\benchdashline
\multicolumn{6}{l}{\textcolor{embink}{\textit{w/ additional VIGIL-specific training}}} \\
Ours + VIGIL RL
 & 55.4 & \embpair{78.0}{75.2}
 & \embpair{37.2}{32.8} & -- & -- \\
\bottomrule
\end{tabularx}
\endgroup
\par
{\fontsize{6}{7}
\selectfont
$W$: world completion; $B$: benchmark success.
The final row is additional VIGIL-specific RL and excluded from the rankings and EB . ${\dagger}$: significantly better than the best unmarked result in the same column ($p<0.05$; two-sided paired permutation tests for Score and McNemar tests for other metrics).
\par}
\end{minipage}\hfill
\begin{minipage}[t]{0.48\textwidth}
\vspace{0pt}
\centering
\includegraphics[width=1\linewidth]{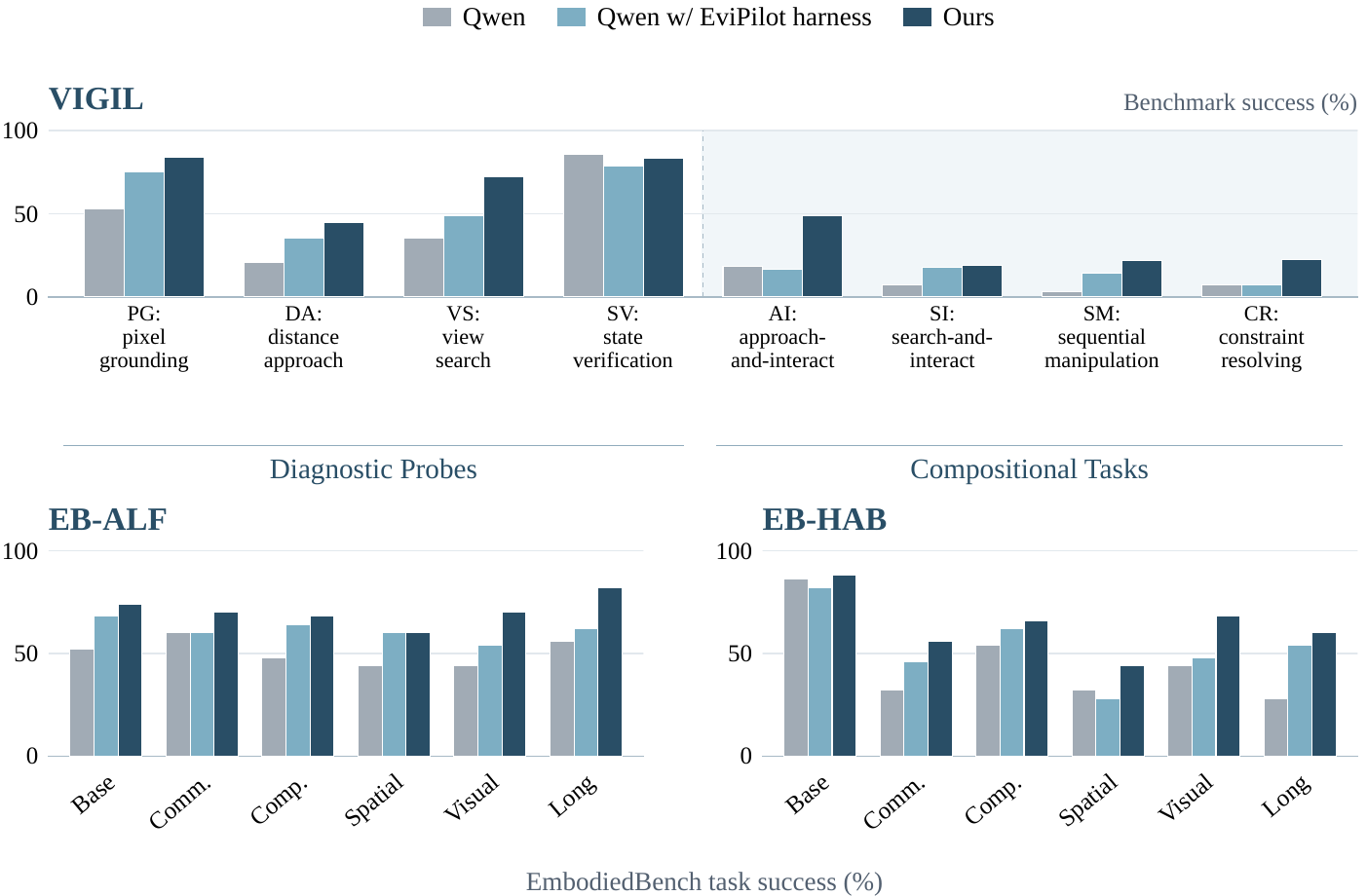}
\vspace{-2mm}
\label{fig:embodied_subtasks}
\end{minipage}
\vspace{-2mm}
\caption{\textbf{Embodied execution results (\%).}
\textbf{Left:} Overall results on VIGIL and EmbodiedBench. VIGIL reports its primary Score and diagnostic and compositional task averages
as $W/B$, where $W$ denotes world completion and $B$ benchmark success.
EB-ALF and EB-HAB report average task success;
$W$ and $B$ are ranked separately. Results with additional VIGIL-specific RL are reported separately and excluded from the rankings.
\textbf{Right:} Subtask results. VIGIL reports benchmark success ($B$), and EmbodiedBench reports task success. 
}
\vspace{-4mm}
\label{fig:embodied_results}
\end{figure*}

\subsection{Results on Closed-Loop Embodied Execution}
\label{sec:embodied_results}

Figure~\ref{fig:embodied_results} shows the embodied execution results on VIGIL and EmbodiedBench. Under the same harness, \modelname{} outperforms the original Qwen backbone and Direct GRPO across all aggregate metrics. Relative to Qwen with the harness, the largest EmbodiedBench gains occur on long-horizon tasks in EB-ALF and visual-appearance tasks in EB-HAB. This demonstrates that offline training can support effective execution across different embodied environments.

\smallskip\noindent\textbf{Effect of the code-based harness.}
Holding the Qwen backbone fixed, incorporating our harness improves all aggregate VIGIL metrics and average success on both EmbodiedBench environments. This shows that the execution framework itself contributes to performance, even without training the model. 
The harness allows the policy to inspect observations, invoke perception tools, and perform intermediate computations before selecting an environment action. The observed gains are consistent with these capabilities providing useful support for embodied decision-making. 

\smallskip\noindent\textbf{Complementary roles of SFT and RL.}
As described in Section~\ref{sec:cold_start}, cold-start SFT directly supervises the evidence-use process, whereas RL encourages further exploration through outcome rewards without prescribing intermediate evidence-use steps. The full recipe outperforms both ablated variants on VIGIL Score and success rates in both EmbodiedBench environments, highlighting the value of this process supervision. SFT alone already achieves strong transfer and a comparable VIGIL Score with the full model, suggesting that demonstrated evidence acquisition, computation, and feedback-guided revision provide a strong foundation for VIGIL's embodied reasoning tasks. Further RL improves EB-ALF and EB-HAB success over SFT alone. Together, these results establish cold-start trajectory supervision as a strong foundation for closed-loop transfer and demonstrate the added value of outcome-driven RL on both EmbodiedBench environments.

Overall, these findings show that post-training on static visual questions can improve decisions under changing observations without environment-specific post-training.

\subsection{Additional Dynamic-Environment Training} 
\label{sec:additional_dynamic_training}

We investigate whether RL via direct environment interaction can further improve the capabilities learned from offline tasks. Starting from
the offline-trained \modelname{}, we perform additional agentic GRPO on 2,781 curated VIGIL training tasks, with task and scene overlap excluded from the evaluation benchmark. The policy jointly selects visual tools and environment actions, receiving a terminal reward from VIGIL's native scoring function, which combines task success, progress, action efficiency, and protocol compliance. Training details are provided in Appendix~\ref{app:dynamic_training}.

Under the same evaluation configuration, this additional training improves VIGIL Score and achieves better world completion ($W$) and benchmark success ($B$), as in Figure~\ref{fig:embodied_results}. Gains are particularly pronounced in distance approach, approach-and-interact, and search-and-interact, whose benchmark success rates increase substantially. These results suggest that environment interaction complements offline evidence-use training by providing feedback on action consequences and task completion.


\subsection{Analysis on Tool Use and Execution Behavior}
\label{sec:behavior_analysis}

We analyze trajectories from both offline benchmarks and embodied executions to examine how tool use varies across task categories and relates to task 
difficulty.

\begin{figure}[t]
\centering
\includegraphics[width=\columnwidth]{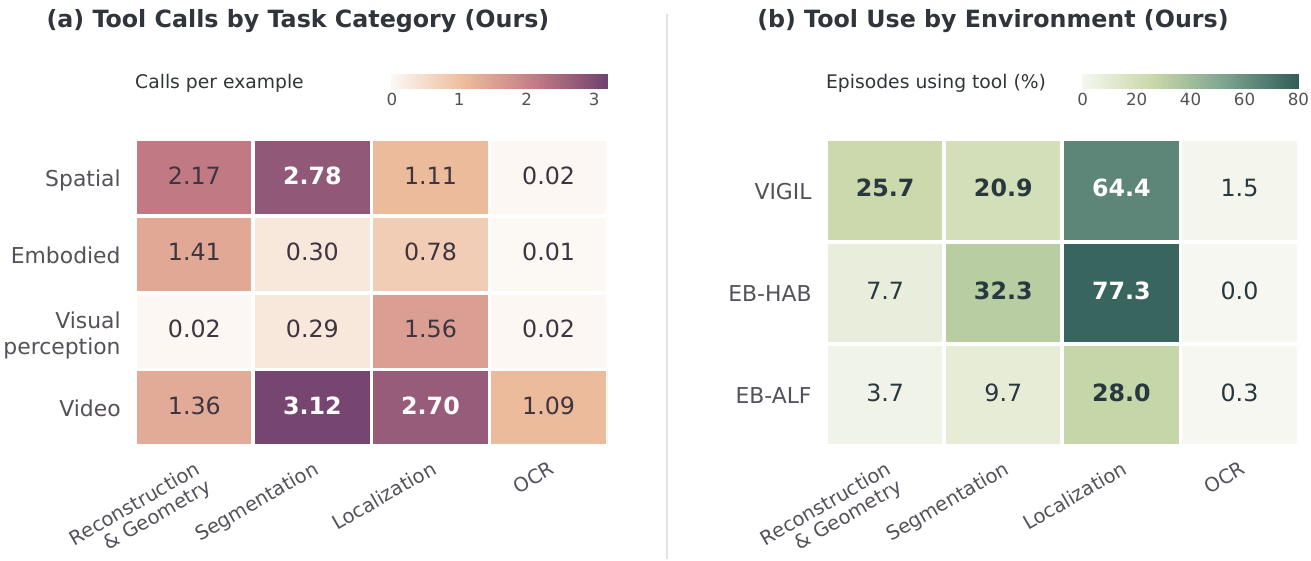}
\vspace{-3mm}
\caption{{Analysis of tool use.}
\textbf{Left}: Average tool calls by task category for \modelname{}. \textbf{Right}: Percentage of episodes in which EviPilot invokes each tool family in embodied execution.
}
\vspace{-3mm}
\label{fig:tool_use_combined}
\end{figure}

\smallskip\noindent\textbf{Task-dependent tool use.} 
Figure~\ref{fig:tool_use_combined} (a) reveals distinct tool-use patterns across task categories. Spatial reasoning emphasizes segmentation and geometry, while embodied reasoning relies more heavily on reconstruction and geometry tools. Visual perception, represented by VStarBench, primarily uses localization. Video tasks exhibit frequent segmentation and localization calls, together with higher OCR usage than other categories. 
However, only 19.3\% of video examples invoke a task API, indicating that these calls are concentrated in a minority of trajectories.  Overall, Segmentation and Reconstruction group are the most frequently invoked tool families, suggesting that the model often gathers both object-level and scene-level evidence.

\smallskip\noindent\textbf{Analysis on Closed-Loop Evidence Use.}
We also analyze trajectories from VIGIL and EmbodiedBench to characterize evidence acquisition during closed-loop execution with environment interaction. 
Figure~\ref{fig:tool_use_combined} (b) reports the fraction of episodes invoking each tool family. Localization is the most widely used tool in all three environments, while reconstruction and geometry are more prevalent in VIGIL than in EmbodiedBench. Tool use also differs between the two EmbodiedBench environments: it appears in most EB-HAB episodes but in fewer on EB-ALF episodes. These patterns complement the offline analysis by showing how evidence acquisition varies with the execution setting.

\begin{figure}[t]
\centering
\includegraphics[width=\columnwidth]{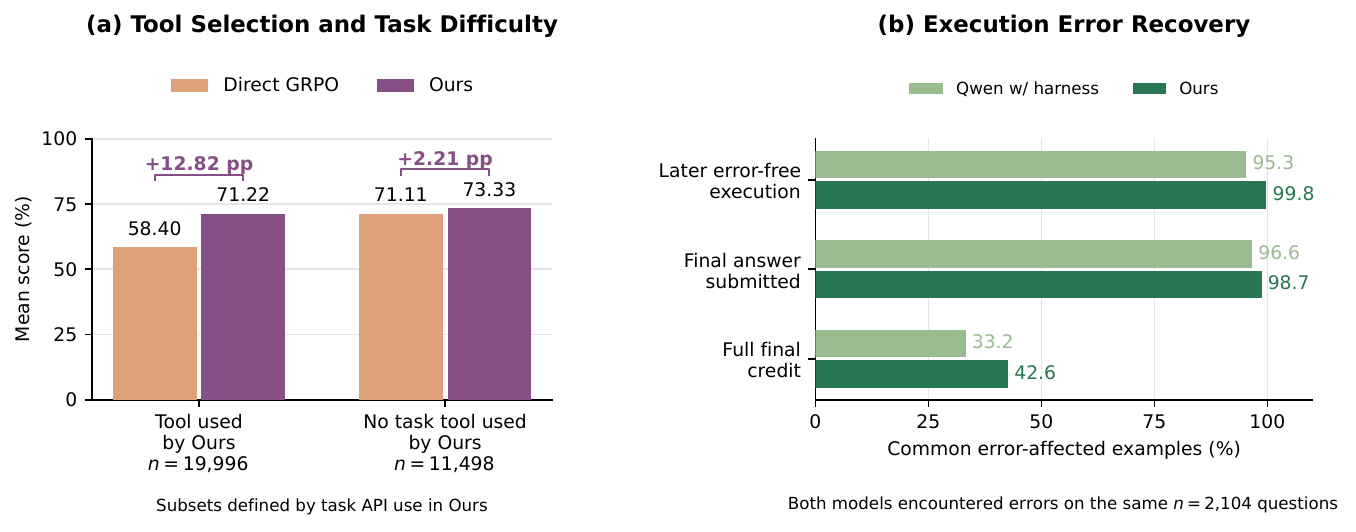}
\vspace{-3mm}
\caption{
\textbf{Left}: Score of Direct GRPO and \modelname{} on the same subsets partitioned by whether \modelname{} uses tools. 
\textbf{Right}: Recovery on questions where both
models encounter execution errors. Later successful execution denotes a subsequent error-free execution; final answer submitted denotes a valid answer submission; full final credit denotes the maximum final evaluation score.
}
\vspace{-3mm}
\label{fig:tool_error_recovery}
\end{figure}

\smallskip\noindent\textbf{Tool selection and task difficulty.}
Figure~\ref{fig:tool_error_recovery} (a) partitions examples according to whether \modelname{} invokes tools and compares
both models on the same subsets. Direct GRPO achieves lower accuracy on the tool-used subset, where \modelname{}
shows a larger improvement over the baseline. These results suggest that \modelname{} tends to effectively invoke tools for harder questions.

\smallskip\noindent\textbf{Recovery after execution errors.}
Models sometimes encounter tool-call and execution errors, although the call-level error rate remains low both models. Common observed failures include exceeding the frame limit of the reconstruction tool, mismatched frame indices, and exceptions when processing arguments. 
Figure~\ref{fig:tool_error_recovery} (b) compares \modelname{} with the original Qwen backbone under the same harness on 2,104 questions where both models encounter execution errors. 
On this shared subset, \modelname{} achieves higher rates of subsequent error-free execution, valid answer submission, and full final credit.
The larger gain in full final credit than in answer submission suggests that the benefits of training extend beyond completing the interaction to reaching correct answers after errors. The remaining gap between valid submission and full credit also leaves room for improving answer correctness after errors in future work.

\begin{figure*}[t]
    \centering
    \includegraphics[width=\textwidth]{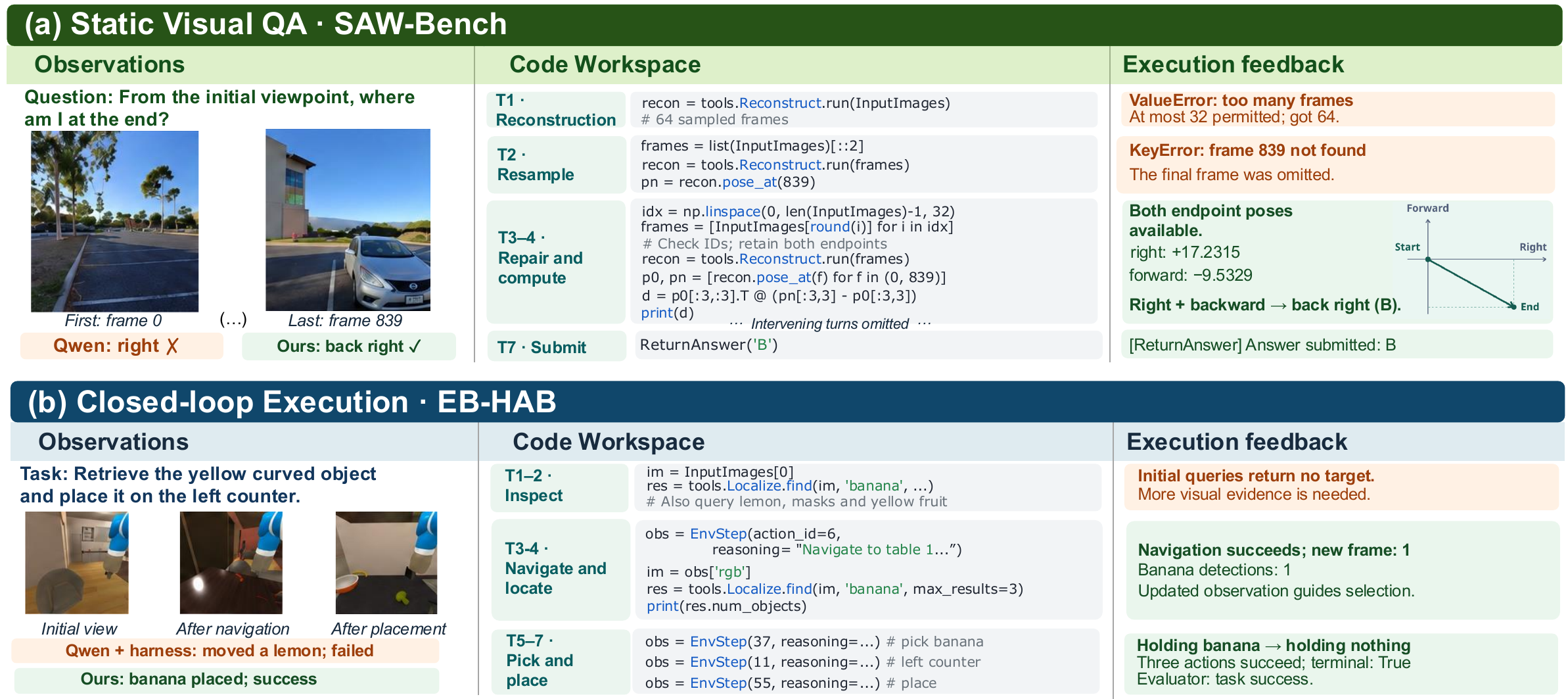}
    \vspace{-5mm}
    \caption{
    Sample analysis of static QA and closed-loop  execution. (a) \modelname{} repairs frame sampling and computes displacement in the initial camera frame to answer a spatial question. (b) It navigates to a new viewpoint, localizes the target in the updated observation, and completes pickup and placement. Code and feedback are abridged, with intermediate steps omitted. T denotes model turns.
    }    \label{fig:sample_analysis}
    \vspace{-5mm}
\end{figure*}

\subsection{Sample Analysis and Case Study}
\label{sec:qualitative_examples}

\noindent\textbf{Trajectories on static QA.}
Figure~\ref{fig:sample_analysis} (a) shows a trajectory on SAW-Bench, with feedback-guided recovery and geometric evidence use in \modelname{}. The question asks for the observer's final location relative to the initial viewpoint. The first reconstruction attempt exceeds the tool's frame limit. Simply reducing the input size does not resolve the task: the next attempt omits the final frame, making its pose unavailable. Using the execution feedback, \modelname{} revises the sampling to satisfy the frame limit while preserving both endpoints. This repair retains the evidence required by the question, instead of only making the tool call executable.

Given camera-to-world poses $(R_0,\mathbf{t}_0)$ and $(R_T,\mathbf{t}_T)$, the model computes the endpoint displacement in the initial camera frame as $
\Delta\mathbf{p}_0
= R_0^\top(\mathbf{t}_T-\mathbf{t}_0).
$
The positive rightward and negative forward components support the answer ``back right.''
The example illustrates how the model translates a  spatial question into executable computation, adapts tool inputs after failure, and uses the evidence to distinguish competing answers. 
Additional examples are in Appendix~\ref{sec:appendix_examples}.

\smallskip\noindent\textbf{Qualitative analysis of embodied execution.}
Figure~\ref{fig:sample_analysis} (b) illustrates how \modelname{} acquires evidence after changing its viewpoint. The task asks the agent to retrieve a yellow curved object and place it on the left counter. Initial localization and segmentation queries return no target. 
The model then navigates to a table and applies localization to the newly returned observation.
This view yields a banana detection, after which the agent picks up and places it on the requested counter. The environment evaluator confirms task success.

The useful behavior is the connection between navigation, refreshed visual evidence, and subsequent action selection. An empty detection in one view does not establish that the target is absent from the scene. On the same episode, Qwen with the harness moves a lemon and ultimately fails, whereas the trained model completes the task. This selected example illustrates successful evidence use during closed-loop execution. Additional examples are in Appendix~\ref{sec:dynamic_cases}.

\section{Related Work}
\label{sec:extended_related_work}

\subsection{Spatial and Embodied Foundation Models}

Recent embodied foundation models improve spatial
understanding, grounding, and planning through specialized multimodal training~\cite{cai2026scaling,yang2026visual,ji2025robobrain}. MiMo-Embodied~\cite{hao2025mimo} combines embodied AI and autonomous driving through multi-stage training. RynnBrain 1.1~\cite{li2026rynnbrain} develops physically grounded capabilities for perception, localization, and planning. Capek0.5~\cite{chen2026capek} combines specialist capabilities through MOPD. These approaches primarily improve the capabilities encoded in model parameters. Our work complements them by training a model to actively acquire external visual evidence, compute over tool outputs, and revise its reasoning using execution feedback.

\subsection{Visual Tool Use and Embodied Harnesses}

Tool-augmented visual reasoning makes intermediate
perception and computation available to models. ViperGPT~\cite{suris2023vipergpt} composes vision modules through generated programs, and Visual Sketchpad~\cite{hu2024visual} incorporates visual
intermediate results into reasoning. VTool-R1~\cite{wu2026vtool}, DeepEyes~\cite{zheng2026deepeyes}, and VISTA-Gym~\cite{lu2026scaling} explore training visual interaction and tool-use policies with RL. Probe-agent~\cite{bhat2026probe} proposes a finetuning recipe to distill trajectories from a teacher model.

Code-based interfaces also connect reasoning with
embodied execution. CaP~\cite{liang2023code}, VoxPoser~\cite{huang2023voxposer}, and CaP-X~\cite{fu2026cap} connect generated programs, perception outputs, and robot control. SpatialClaw~\cite{cho2026spatialclaw} supports iterative spatial reasoning through a persistent Python kernel, and pySpatial~\cite{luo2026pyspatial} synthesizes programs for spatial queries and demonstrates route-plan execution.
ASPIRE~\cite{lu2026aspire} and RATs~\cite{zhang2026rats} develop reusable skills
through execution feedback and program revision. Other harnesses organize the interface to execution: Harness VLA~\cite{zhang2026harnessvla} combines memory-guided primitive selection with a frozen VLA, Show-Harness~\cite{chen2026show} exposes semantic action units, Goal2skill~\cite{liu2026goal2skill} combines adaptive planning with a verifier,
and RoboHarness~\cite{qu2026roboharness} provides a visual-geometric control interface for embodied manipulation.

SpaceTools~\cite{chen2026spacetools} is close to our work. It learns coordination among visual tools through interactive RL and demonstrates closed-loop manipulation. Its interface includes structured tool calls, code execution, and reusable tool outputs. Our main transfer experiment uses visual-question post-training without environment-action demonstrations, followed by frozen-policy evaluation on VIGIL and EmbodiedBench through a shared code-based interface.


\subsection{Agentic Post-Training for Embodied Execution}

Agentic post-training optimizes the model responsible
for selecting tools, interpreting feedback, and choosing subsequent actions. DeepEyesV2~\cite{hong2026deepeyesv2} uses cold-start
training followed by RL to develop multimodal tool use. For embodied execution, CaP-RL~\cite{fu2026cap} optimizes generated control programs using environment rewards, while Guava~\cite{liu2026guava} combines embodied supervised trajectories with RL for long-horizon manipulation. AgenticRoboRL~\cite{liu2026agenticroborl} combines SFT and multi-turn RL across harnesses that invoke VLA skills or generate control code, and keeping execution components fixed.
CaPtain~\cite{fan2026captain} post-trains code-as-policy agents through a perception-and-motion harness, using a critic with access to privileged simulator state to assign credit during training.

Previous work shows that reasoning capabilities acquired through text-based post-training can transfer to visual reasoning and decision-making~\cite{liu2025x,hu2026praxis}.
Our main policy is trained through live tool interaction on static visual questions with fixed inputs and verifiable answer rewards. This setting provides supervision for evidence acquisition, computation, and feedback-guided revision without requiring state-changing environment rollouts. We then evaluate whether these behaviors support closed-loop execution. Further VIGIL-specific RL is reported separately, distinguishing transfer from visual-question training from improvements obtained through additional environment interaction.
\section{Conclusion}

We presented \modelname{}, an agentic VLM that learns to acquire and use visual evidence through a unified code-based harness. The harness enables the model to compose perception tools and computation, reuse intermediate results, and revise operations based on execution feedback.
Through cold start SFT and outcome-driven RL on fixed-input visual questions, \modelname{} improves visual reasoning and transfers to closed-loop embodied execution on VIGIL and EmbodiedBench without environment-specific post-training.

\section{LLM Usage Statement}
We use Qwen3.8-Max to generate candidate trajectories for cold-start supervised fine-tuning, retaining trajectories whose final answers pass task-specific verification. We use Qwen3.5-122B-A10B as an LLM judge for benchmark  evaluation. We also use ChatGPT and Codex for grammar checking, language editing, and assistance with code development. The authors review the resulting text edits and  AI-assisted code and take full responsibility for the manuscript, implementation, experimental procedures, and reported results.

{
    \small
    \bibliographystyle{ieeenat_fullname}
    \bibliography{main}
}

\maketitlesupplementary
\setcounter{page}{1}

\section{Training Details}

\subsection{Training Data Construction and Composition}
\label{app:training_data}

\smallskip\noindent\textbf{Data sources and representation.} We assemble visual questions covering spatial and embodied reasoning,
supplemented with general visual reasoning and visual mathematics. Sources include SenseNova-SI~\cite{cai2026scaling}, 
MindCube~\cite{yin2025spatial}, SAT~\cite{ray2025satdynamicspatialaptitude}, VSI-590K~\cite{yang2026cambrian}, EmbSpatial~\cite{du2024embspatial}, SPAR~\cite{zhang2025from}, RoboPoint~\cite{yuan2024robopoint}, RoboRefIt~\cite{lu2023vl}, and robot affordance and grounding collections~\cite{chen2026capek}. 
We convert these collections into a common question-level representation comprising visual inputs, a question, a reference answer, and metadata specifying the source, task family, task subtype, and verification rule. Units and coordinate conventions are retained where applicable. Visual inputs are represented as individual images or ordered image sequences, allowing single-image, multi-view, and video-derived questions to share the same harness interface. 

\smallskip\noindent\textbf{Deduplication and quality control.}
We identify duplicate question--answer records using normalized question text and ordered image content, and isolate records with conflicting answers for the same visual input and question. The preprocessing pipeline checks media readability, consistency between image placeholders and supplied images, and compatibility between reference answers and their assigned verifiers. Examples with unresolved annotation conflicts, ambiguous answer options, or unsupported verification requirements are excluded or deferred.

\smallskip\noindent\textbf{Answer formats and verification.}
Each example is associated with a task-specific verifier $\mathcal V_q(\hat y,y)$, selected according to its answer format and task metadata. Discrete questions use answer matching, counting questions use exact numerical scoring, and continuous metric and area estimates use relative-accuracy scoring. Point and bounding-box predictions use geometric or mask-based checks, while mathematical answers use equivalence checks where supported. Scores retain partial credit when defined by the task and are used for trajectory filtering and outcome-based reinforcement learning.

For offline training, all examples in this collection use fixed visual inputs, including those involving perspective changes, action consequences, and navigation. The model may perform multiple harness interactions to acquire and combine evidence, but these interactions do not change the underlying scene. This setting trains reasoning about embodied tasks from supplied observations; direct interaction with changing scenes is introduced separately in dynamic-environment training.

\smallskip\noindent\textbf{Training--evaluation separation.}
For all source datasets, we follow their official train--test split and use only the training split for data construction.
Before constructing the upstream training and validation splits, we group examples connected by shared images or identifiable scene and video metadata. Existing held-out groups remain excluded from training. We screen training candidates against benchmark evaluation data and exclude candidates that match benchmark images by decoded RGB content or share identifiable benchmark scene or video identities. Exclusion is applied to the connected groups containing these matches. The resulting upstream splits pass checks for disjoint exact RGB content, input identities, and connected groups. These checks address exact media overlap and known scene identities.

\subsection{Training Details}
\label{app:training_implementation}

\smallskip\noindent\textbf{Cold-start SFT.}
We initialize the model from Qwen3.6-35B-A3B and perform full-parameter SFT. The dataset contains 21,288 clean trajectories and 3,117 recovery trajectories. Training runs for one epoch, with a global batch size of 128. We use Adam with a 5\% warm-up phase and cosine decay to $10^{-6}$. All model components, including the vision encoder and multimodal connector, are trainable. The loss covers assistant-generated reasoning, code, and answers across interaction turns; prompts and tool observations are masked. We use BF16 precision and disable sequence packing.

\smallskip\noindent\textbf{Agentic GRPO.}
The final SFT checkpoint then serves as the starting point for GRPO. Each optimizer update uses 64 questions and eight sampled trajectories per question, giving 512 trajectories per update. For reward function, we set $\lambda_{\mathrm{fmt}}=0.1$. For verified no-op turns, we set $\lambda_{\mathrm{noop}}=0.05$.
We train for one epoch. Rewards are normalized within each group of eight trajectories. The policy-ratio clipping parameter is 0.2, and the KL-loss coefficient is 0.01. We use one policy minibatch per update. Policy losses are applied only to model-generated tokens; tool observations remain conditioning information.

\begin{figure}[t]
\centering
\includegraphics[width=\columnwidth]{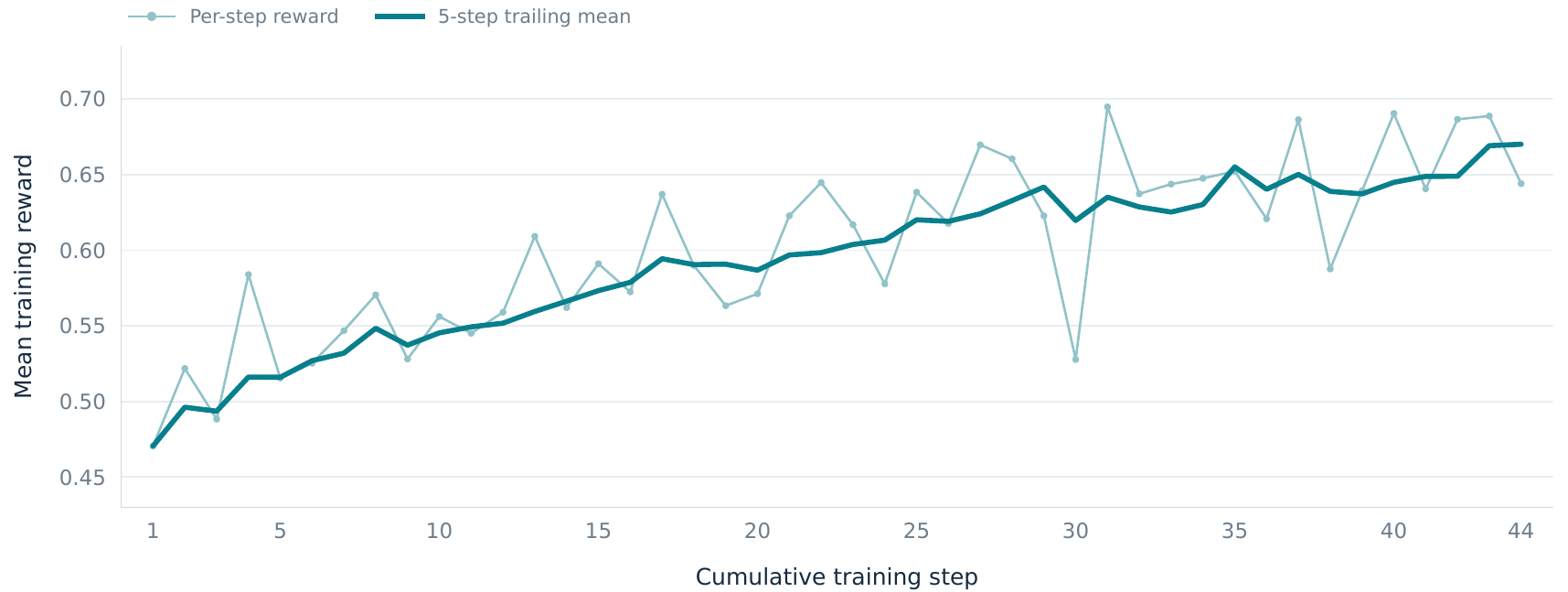}
\vspace{-6mm}
\caption{Training curve on VIGIL-specific RL.
}
\vspace{-4mm}
\label{fig:vigil_training_curve}
\end{figure}

\subsection{Details of Continue Training on VIGIL}
\label{app:dynamic_training}

\smallskip\noindent\textbf{Training tasks.}
We continue training our model on Vigil environment with a fixed manifest of 2,781 tasks:
143 in iTHOR and 2,638 in ProcTHOR. 
The manifest is a subset of a 7,462-task candidate pool constructed by validating task resources, removing duplicate task content and historically rejected tasks, and excluding evaluation tasks and scenes. Scene-overlap checks use scene references, iTHOR scene identifiers, and canonicalized ProcTHOR
house content.

\smallskip\noindent\textbf{Interactive rollouts.}
Each rollout starts from a fresh simulator reset and uses the same Python interface for perception, spatial computation, and environment actions. The policy receives RGB observations, the task instruction, and the permitted interaction history; privileged evaluator state is used only for scoring. Environment actions retain each task's native budget.

\smallskip\noindent\textbf{Terminal reward.}
We use VIGIL's native primary score, rather than a binary completion reward or a separate reward for tool use. Before applying the benchmark's failure caps, the score is
\begin{equation}
    r_{\mathrm{raw}}(\tau)
    = 0.60\,s(\tau)
      + 0.15\,p(\tau)
      + 0.15\,e(\tau)
      + 0.10\,c(\tau),
    \label{eq:dynamic_reward}
\end{equation}
where $s$ denotes benchmark success, requiring both world-goal satisfaction and successful terminal reporting; $p\in[0,1]$ is task progress; and $e=\operatorname{clip}_{[0,1]}(1-N/T)$ measures action efficiency for $N$ actions under budget $T$. Compliance penalizes protocol failures, false reports, unsafe termination, and invalid actions according to the native evaluator. Specifically,
\begin{equation}
\begin{aligned}
c=\operatorname{clip}_{[0,1]}\bigl[
    &1-0.7I_{\mathrm{protocol}}
      -0.4I_{\mathrm{false\ report}}\\
    &-0.6I_{\mathrm{unsafe}}
      -\min(0.3,N_{\mathrm{invalid}}/T)
\bigr].
\end{aligned}
\end{equation}
The final reward is capped at 0.02 for a protocol failure, otherwise at 0.08 for a false report, and otherwise at 0.10 for termination without a report. 

\smallskip\noindent\textbf{Policy optimization.}
Each update uses 64 task instances with eight independently reset rollouts per task, yielding 512 trajectories.
The loss applies to model-generated tokens, including reasoning, tool requests, environment-action code, and terminal reports; tool and environment outputs are conditioning information and receive no policy loss.  The training curve is shown in Figure~\ref{fig:vigil_training_curve}.

\subsection{Harness Tools and Implementation}
\label{app:harness_details}

\smallskip\noindent{\tenbf Execution interface.}
The harness exposes a single model-facing execution tool, \texttt{run\_python}; tool functions are called inside its persistent kernel. The kernel preloads \texttt{InputImages}, public \texttt{Metadata}, the \texttt{tools} namespace, numerical utilities, \texttt{show}, and \texttt{ReturnAnswer}. Original-resolution input images and intermediate arrays remain accessible in memory. Model code runs under an allowlisted execution policy that restricts direct file and process access. GPU-backed perception calls are dispatched to a separate tool service, while geometric processing, inspection, and visualization operate on returned objects. Benchmark adapters can additionally inject \texttt{EnvStep} into the same kernel. Table~\ref{tab:harness_tools} lists the enabled tool namespaces, top-level kernel primitives, and adapter entry points with their capabilities and concrete implementation backends.~\footnote{We use the DA3NESTED-GIANT-LARGE-1.1 checkpoint for reconstruction,
the 19-08-2026 checkpoint of Falcon-Perception for localization, and the real-world $\times4$ checkpoint of Swin2SR for enhancement. OCR uses EasyOCR with the \texttt{craft\_mlt\_25k} detector and \texttt{zh\_sim\_g2} recognizer, configured for simplified Chinese and English. Novel-view rendering is computed locally from
reconstructed points.} 

\smallskip\noindent{\tenbf Progressive tool disclosure.}
The namespaces under \texttt{tools} are Python APIs inside the execution
session rather than independent model-facing tools. The initial system prompt
inlines eight high-frequency entry points and short contracts for their common
artifacts. The remainder of the policy-filtered catalog is disclosed on demand:
\texttt{Help.list} enumerates enabled methods;
\texttt{Help.describe} returns the signatures, return types, and full contract
for a selected namespace or method, while \texttt{Help.inspect} provides a
bounded structural view of an existing artifact. Table~\ref{tab:harness_public_contracts}
provides a paper-side reference for the canonical public API; it is not part
of the model context. Listing~\ref{lst:harness_prompt} reproduces the exact
compact prompt generated by the current harness configuration.

\smallskip\noindent{\tenbf Coordinates and object contracts.}
Frame identifiers refer to source frames rather than positions in a sampled list. Localization and OCR coordinates use normalized $[1,1000]$ coordinates on the supplied image. Masks and reconstructed point maps retain frame and source information, and spatial queries check their compatibility. Camera-$z$ depth differs from Euclidean distance, and 3D coordinates from independent reconstructions are not assumed to share a reference frame. Object-position summaries represent visible surfaces rather than physical object centers. Point and box answer helpers convert explicitly specified coordinates into the public task-required format; they do not determine correctness.

\begin{table*}[t]
\centering
\footnotesize
\setlength{\tabcolsep}{4pt}
\renewcommand{\arraystretch}{1.04}
\caption{\textbf{Harness Python interfaces, capabilities, and backends.}
The first block lists top-level kernel primitives and the simulator entry
point; the second lists the public class-like namespaces under \texttt{tools}.
The backend column gives only the model, library, runtime, simulator sandbox,
or in-repository implementation.}
\label{tab:harness_tools}
\begin{tabularx}{\textwidth}{
    @{}
    >{\raggedright\arraybackslash\ttfamily}p{0.20\textwidth}
    >{\raggedright\arraybackslash}p{0.47\textwidth}
    >{\raggedright\arraybackslash}X
    @{}
}
\toprule
\rmfamily\bfseries Python interface &
\rmfamily\bfseries Capability and principal artifacts &
\rmfamily\bfseries Backend \\
\midrule
\multicolumn{3}{@{}l}{\rmfamily\bfseries Top-level kernel interfaces (outside \texttt{tools})}\\
\addlinespace[2pt]
print() &
Emits textual stdout; the harness captures it in the \texttt{run\_python}
execution feedback returned to the model context. &
Python built-in. \\

show() &
Queues supported visual values for the next model turn and returns
\texttt{None}. &
In-repository Python code. \\

ReturnAnswer() &
Records a nonempty text or scalar answer for static QA; execution continues,
and the last submission wins. &
In-repository Python code. \\

EnvStep() &
Entry point for simulator interaction; executes one native environment action
and returns the updated RGB observation with public feedback. &
VIGIL/EmbodiedBench simulator sandbox services. \\
\midrule
\multicolumn{3}{@{}l}{\rmfamily\bfseries Class-like namespaces under \texttt{tools}}\\
\addlinespace[2pt]
tools.Localize &
Open-vocabulary object localization; aligned points, boxes, labels, and an
optional overlay. &
Falcon-Perception~\cite{bevli2026falcon}. \\

tools.Segment &
Text-, point-, and box-prompted single-image segmentation and instance counts;
\texttt{PerFrameMask}. &
SAM~3~\cite{carion2026sam}. \\

tools.Track &
Text-, point-, and box-seeded video object tracking over an explicit frame
window; frame-aligned masks. &
SAM~3~\cite{carion2026sam}. \\

tools.OCR &
Chinese/English scene-text detection and recognition; strings, source-aligned
boxes, confidences, and an overlay. &
EasyOCR\footnotemark. \\

tools.Orientation &
Camera-relative azimuth, elevation, roll, confidence, and optional
reference-relative rotation. &
Orient-Anything V1 Large~\cite{orient_anything}. \\

tools.Enhance &
Image or crop restoration with mappings from the enhanced grid back to source
coordinates; \texttt{EnhancedImage}. &
Swin2SR~\cite{conde2022swin2sr}. \\

tools.Reconstruct &
Multi-frame depth, point maps, confidence, intrinsics, poses, cached depth
views, and observed-point novel views. &
Depth Anything~3~\cite{lin2025depth}; NumPy, Pillow, SciPy. \\

tools.FrameAlign &
Gravity/ground alignment and optional first-camera yaw normalization; a new
\texttt{Reconstruction}. &
NumPy. \\

tools.Spatial &
Mask--reconstruction composition, 3D lifting, object depth/position summaries,
and diagnostic triptychs. &
NumPy, Pillow. \\

tools.SceneMap &
Occupancy/traversability grids, landmark relations, route search, and
bird's-eye visualization. &
NumPy, Pillow. \\

tools.Mask &
Mask area, robust centroid and box, intersection-over-union, and boolean
intersection. &
NumPy. \\

tools.Geometry &
3D distances, angles, projections, rotations, transforms, and ground-plane
fitting. &
NumPy, SciPy. \\

tools.Time &
Conversions between absolute source-frame identifiers, seconds, and frame
ranges. &
In-repository Python code. \\

tools.Visualize &
Box, line, and point overlays plus one-dimensional diagnostic plots. &
Pillow, Matplotlib, NumPy. \\

tools.Help &
Central progressive discovery of enabled methods/contracts and bounded
inspection of runtime artifacts. &
In-repository Python code. \\

tools.Answer &
Validation and task-specific serialization of point and box answers; strings
for explicit submission. &
In-repository Python code. \\
\bottomrule
\end{tabularx}
\vspace{2mm}
\end{table*}
\footnotetext{\url{https://github.com/jaidedai/easyocr}}

\smallskip\noindent{\tenbf Feedback and persistence.}
Text and image budgets limit model-visible feedback rather than the underlying arrays. The built-in \texttt{print()} function emits textual stdout; the harness captures it in the \texttt{run\_python} execution feedback returned to the model context. The top-level \texttt{show()} primitive queues overlays or depth views for the next model turn and returns \texttt{None}; it is not a method under \texttt{tools}. Existing objects can instead be inspected without rerunning perception. Environment actions automatically queue the new observation for the next model turn. Execution is not transactional: an error does not undo completed computations or an already executed environment action.

\smallskip\noindent{\tenbf Environment adapters and stopping.}
In static QA, the top-level \texttt{ReturnAnswer()} primitive records a nonempty string, integer, or float; execution continues to the end of the cell and the last submission wins. A plain final response also submits an answer. Dynamic adapters instead inject the top-level \texttt{EnvStep()} interface into the kernel. Both VIGIL and EmbodiedBench use it as the unified simulator-interaction entry point. The permitted actions remain benchmark-specific: VIGIL provides \texttt{navigate}, \texttt{look}, \texttt{interact\_pixel}, and \texttt{report}, whereas EmbodiedBench uses its current episode-specific action catalog. Each call returns the updated RGB observation and public environment feedback. VIGIL requires its prescribed \texttt{report} action where applicable, whereas EmbodiedBench follows its native terminal conditions.

\section{Evaluation Details}
\label{sec:app_eval_details}
\subsection{Static Benchmark Evaluation}
For the offline evaluation, we use the MindCube-Tiny subset and all 14 categories of the BLINK validation set. For 3DSRBench, we evaluate records using one option ordering per circular group, retaining the provided flipped examples and scoring each record independently without CircularEval or paired FlipEval aggregation.
For MVBench, we exclude Fine-grained Pose. Video-MME is evaluated without additional subtitle or audio inputs.

All compared settings use shared canonical task inputs, including question text, visual observations, and task-specific output requirements. VSI-Bench, MVBench, and Video-MME use the provided sequences of 64 ordered frames. For SAW-Bench, we uniformly sample up to 64 frames from each source video. RoboSpatial-Home context questions require point predictions in normalized $[0,1000]$ image coordinates, which are mapped back to the source image grid for mask-based evaluation. Reference answers and scoring masks are used only during evaluation and are not provided as inputs to the evaluated model or its tools.

\smallskip\noindent\textbf{Judge-Assisted Evaluation.}
We evaluate all models using a shared, benchmark-specific scoring protocol, with Qwen3.5-122B-A10B as the LLM judge (thinking disabled, temperature $0$, seed $42$). Judge-assisted scoring is applied to Video-MME, MVBench, VSI-Bench, OmniSpatial, MindCube, SPAR-Bench, 3DSRBench, BLINK, ERQA, and VStarBench, as well as the compatibility and configuration questions in RoboSpatial-Home. The judge receives the question, reference answer, and model prediction, and follows benchmark-specific instructions for answer matching or numerical scoring. Others are using rule-based method to extract and match answers.

Tasks with directly computable criteria retain deterministic scoring.  For context questions in RoboSpatial-Home, predicted points in $[0,1000]$ normalized coordinates are mapped to the original image grid and scored against the annotated validity mask. A point inside a valid region receives a score of one, and an invalid or out-of-bounds point receives zero; scores are averaged when multiple points are returned. Predictions with no parseable point receive zero. Reference masks are used only for evaluation and are not exposed to the model or its tools.

\smallskip\noindent\textbf{Inference Configuration.}
For the Qwen-based comparisons, we enable thinking and use
temperature 1.0, top-$p$ 0.95, top-$k$ 20, a presence penalty of 1.5.  
For offline evaluation, all models with our harness share a context limit of 40,960 tokens, up to 16,384 generated tokens per model call, and at most 20 model turns per question. The direct-reasoning baselines, use a single model call with a 40,960-token context limit. 
Table~\ref{tab:inference_statistics} shows the statistics of samples across the 12 offline benchmarks.

\begin{table}[t]
    \centering
    \small
    \setlength{\tabcolsep}{3pt}
    \caption{Inference statistics over the same examples across the 12 offline benchmarks.
    Generated tokens include reasoning, code, and
    final answers across all model turns.}
    \label{tab:inference_statistics}
    \begin{tabular}{lrrr}
        \toprule
        Model & Turns & \shortstack{Perception\\calls}
        & \shortstack{Generated\\tokens} \\
        \midrule
        Qwen (direct) & 1.00 & 0.00 & 6,083 \\
        Direct GRPO (direct) & 1.00 & 0.00 & 4,459 \\
        \midrule
        Qwen + harness & 3.09 & 2.09 & 4,345 \\
        Direct GRPO + harness & 2.56 & 1.66 & 3,547 \\
        \modelname{} & 5.53 & 4.96 & 6,835 \\
        \bottomrule
    \end{tabular}
\end{table}

\begin{table*}[t]
\centering
\caption{VIGIL evaluation. We report the primary score (Score), world completion ($W$), and benchmark success ($B$); task families report $W/B$ (\%). PG: pixel grounding; DA: distance approach; VS: view search; SV: state verification; AI: approach-and-interact; SI: search-and-interact; SM: sequential manipulation; CR: constraint resolving.
Bold and underlined values indicate the best and second-best scores in each column, including ties.
Results with additional VIGIL-specific RL are reported separately and excluded from these rankings.}
\vspace{-4mm}
\label{tab:vigil_results}
\begingroup
\definecolor{vigilink}{HTML}{29485D}
\definecolor{vigilours}{HTML}{E5EFF6}
\fontsize{9}{9}\selectfont
\setlength{\tabcolsep}{1.7pt}
\renewcommand{\arraystretch}{1.30}
\newcommand{\vigilpair}[2]{%
  \mbox{#1\textcolor{black!45}{/}#2}}

\begin{tabularx}{\textwidth}{
  @{}lccc*{8}{>{\centering\arraybackslash}X}@{}
}
\toprule[0.8pt]
 & \multicolumn{3}{c}{
     \textcolor{vigilink}{\textbf{Overall}}}
 & \multicolumn{4}{c}{
     \textcolor{vigilink}{\textbf{Diagnostic Probes} $W/B$}}
 & \multicolumn{4}{c}{
     \textcolor{vigilink}{\textbf{Compositional Tasks} $W/B$}} \\
\cmidrule(lr){2-4}
\cmidrule(lr){5-8}
\cmidrule(l){9-12}
\textbf{Model} & \textbf{Score} & $W$ & $B$
 & PG & DA & VS & SV & AI & SI & SM & CR \\
\midrule

Embodied-R1.5
 & 31.7 & 33.4 & 31.7
 & \vigilpair{74.4}{74.4}
 & \vigilpair{\textbf{59.2}}{\textbf{58.4}}
 & \vigilpair{10.4}{10.4}
 & \vigilpair{\textbf{96.0}}{83.2}
 & \vigilpair{14.4}{14.4}
 & \vigilpair{0.8}{0.8}
 & \vigilpair{6.4}{6.4}
 & \vigilpair{5.6}{5.6} \\

RynnBrain1.1-9B
 & 29.1 & 34.3 & 23.4
 & \vigilpair{73.6}{48.0}
 & \vigilpair{36.0}{26.4}
 & \vigilpair{47.2}{16.8}
 & \vigilpair{\textbf{96.0}}{\underline{84.0}}
 & \vigilpair{16.8}{9.6}
 & \vigilpair{0.0}{0.0}
 & \vigilpair{1.6}{0.0}
 & \vigilpair{3.2}{2.4} \\

Qwen3.6-35B-A3B
 & 30.2 & 37.4 & 28.8
 & \vigilpair{76.0}{52.8}
 & \vigilpair{22.4}{20.8}
 & \vigilpair{36.0}{35.2}
 & \vigilpair{\textbf{96.0}}{\textbf{85.6}}
 & \vigilpair{41.6}{18.4}
 & \vigilpair{11.2}{7.2}
 & \vigilpair{4.0}{3.2}
 & \vigilpair{12.0}{7.2} \\

\addlinespace[1pt]
\multicolumn{12}{l}{
  \textcolor{vigilink}{\textit{w/ EviPilot harness}}} \\

Qwen3.6-35B-A3B
 & 39.5 & 41.1 & 36.7
 & \vigilpair{75.2}{75.2}
 & \vigilpair{35.2}{35.2}
 & \vigilpair{54.4}{48.8}
 & \vigilpair{92.8}{78.4}
 & \vigilpair{23.2}{16.8}
 & \vigilpair{\underline{18.4}}{\underline{17.6}}
 & \vigilpair{\underline{16.0}}{\underline{14.4}}
 & \vigilpair{13.6}{7.2} \\

Direct GRPO
 & 38.5 & 40.0 & 35.5
 & \vigilpair{75.2}{75.2}
 & \vigilpair{31.2}{31.2}
 & \vigilpair{53.6}{47.2}
 & \vigilpair{91.2}{77.6}
 & \vigilpair{32.0}{21.6}
 & \vigilpair{9.6}{8.0}
 & \vigilpair{13.6}{12.0}
 & \vigilpair{13.6}{11.2} \\

\rowcolor{vigilours}
\textcolor{vigilink}{\textbf{Ours}}
 & \textbf{50.5} & \textbf{52.0} & \textbf{49.5}
 & \vigilpair{\textbf{84.0}}{\textbf{84.0}}
 & \vigilpair{44.8}{44.8}
 & \vigilpair{\underline{72.0}}{\textbf{72.0}}
 & \vigilpair{92.8}{83.2}
 & \vigilpair{\textbf{53.6}}{\textbf{48.8}}
 & \vigilpair{\textbf{20.8}}{\textbf{19.2}}
 & \vigilpair{\textbf{23.2}}{\textbf{21.6}}
 & \vigilpair{\textbf{24.8}}{\textbf{22.4}} \\

\rowcolor{vigilours!50}
\quad w/o RL
 & \underline{49.5} & \underline{51.6} & \underline{47.4}
 & \vigilpair{\underline{80.8}}{\underline{80.8}}
 & \vigilpair{\underline{52.8}}{\underline{49.6}}
 & \vigilpair{\textbf{75.2}}{\underline{71.2}}
 & \vigilpair{92.0}{79.2}
 & \vigilpair{\underline{50.4}}{\underline{46.4}}
 & \vigilpair{17.6}{15.2}
 & \vigilpair{\textbf{23.2}}{\textbf{21.6}}
 & \vigilpair{\underline{20.8}}{\underline{15.2}} \\

\rowcolor{vigilours!50}
\quad w/o SFT
 & 39.2 & 40.3 & 36.4
 & \vigilpair{76.8}{76.8}
 & \vigilpair{28.8}{28.8}
 & \vigilpair{57.6}{53.6}
 & \vigilpair{\underline{93.6}}{77.6}
 & \vigilpair{24.8}{20.8}
 & \vigilpair{12.0}{11.2}
 & \vigilpair{15.2}{12.0}
 & \vigilpair{13.6}{10.4} \\

\benchdashline
\multicolumn{12}{l}{
  \textcolor{vigilink}{
    \textit{w/ additional VIGIL-specific training}}} \\

Ours + VIGIL RL
 & 55.4 & 57.6 & 54.0
 & \vigilpair{86.4}{86.4}
 & \vigilpair{63.2}{63.2}
 & \vigilpair{70.4}{69.6}
 & \vigilpair{92.0}{81.6}
 & \vigilpair{63.2}{56.8}
 & \vigilpair{38.4}{32.0}
 & \vigilpair{23.2}{22.4}
 & \vigilpair{24.0}{20.0} \\

\bottomrule[0.8pt]
\end{tabularx}
\endgroup
\vspace{-4mm}
\end{table*}

\subsection{VIGIL}
\label{sec:vigil_setup}

VIGIL~\cite{chen2026done} evaluates embodied reasoning under partial observability in iTHOR and ProcTHOR scenes. The evaluation covers eight task families, from local visual decisions to multi-step interactions. 
Table~\ref{tab:vigil_setup} lists the episode counts and
environment-action budgets for the full 1,000-task VIGIL
evaluation set.

\begin{table}[t]
    \centering
    \small
    \setlength{\tabcolsep}{4pt}
    \begin{tabular}{lrr}
        \toprule
        Task family & Episodes & Actions \\
        \midrule
        S1: Pixel grounding & 125 & 5 \\
        S2: Distance approach & 125 & 12 \\
        S3: View search & 125 & 20 \\
        S4: State recognition & 125 & 5 \\
        T1: Grounded interaction & 125 & 25 \\
        T2: Search then interact & 125 & 35 \\
        T3: Sequential manipulation & 125 & 30 \\
        T4: Constraint resolving & 125 & 40 \\
        \midrule
        Total & 1,000 & -- \\
        \bottomrule
    \end{tabular}
    \caption{{VIGIL evaluation setup.}}
    \label{tab:vigil_setup}
\end{table}

The policy receives the public task instruction, egocentric RGB observations, and the permitted action schemas. The action interface provides \texttt{navigate}, \texttt{look}, \texttt{interact\_pixel}, and \texttt{report}, called through the unified \texttt{EnvStep()} entry point in the persistent Python session. Pixel interactions use integer coordinates in $[0,1000]$ relative to the current image. Outputs from perception tools are explicitly converted when their coordinate convention differs from the environment interface.

We use RGB-only public observations without simulator-provided depth, camera poses, hidden object state, or action-success feedback. The model can obtain predicted geometric evidence through the harness tools and inspect subsequent RGB frames to assess the effects of its actions. A terminal \texttt{report} action consumes one environment action; for state-recognition tasks, the model reports the observed state label, such as \texttt{on}, \texttt{off}, \texttt{open}, or \texttt{closed}.

Evaluation uses the frozen simulator's task and settlement rules. We distinguish world-goal satisfaction from successful episode completion, which additionally requires an appropriate terminal report. We report the benchmark's primary score, which combines completion, progress, efficiency, and compliance under its prescribed penalties, together with world-success and episode-success rates. The complete results are shown in Table~\ref{tab:vigil_results}.

\begin{table*}[t]
\centering
\caption{EmbodiedBench results on EB-ALF and EB-HAB. Values are task success rates (\%). Bold and underlined values indicate the best and second-best scores in each column across all displayed models, including ties.}
\vspace{-3mm}
\label{tab:eb_results}
\begingroup
\definecolor{ebink}{HTML}{29485D}
\definecolor{ebours}{HTML}{E5EFF6}
\fontsize{9}{9}\selectfont
\setlength{\tabcolsep}{2.0pt}
\renewcommand{\arraystretch}{1.28}

\begin{tabularx}{\textwidth}{@{}l*{14}{>{\centering\arraybackslash}X}@{}}
\toprule[0.8pt]
 & \multicolumn{7}{c}{\textcolor{ebink}{\textbf{EB-ALF}}}
 & \multicolumn{7}{c}{\textcolor{ebink}{\textbf{EB-HAB}}} \\
\cmidrule(lr){2-8}\cmidrule(l){9-15}
\textbf{Model}
 & \textbf{Avg.} & Base & Comm. & Comp. & Spatial & Visual & Long
 & \textbf{Avg.} & Base & Comm. & Comp. & Spatial & Visual & Long \\
\midrule

Embodied-R1.5
 & 14.7 & 20.0 & 18.0 & 14.0 & 18.0 & 12.0 & 6.0
 & 21.7 & 56.0 & 6.0 & 18.0 & 22.0 & 12.0 & 16.0 \\

RynnBrain1.1-9B
 & 35.3 & 46.0 & 42.0 & 38.0 & 28.0 & 20.0 & 38.0
 & 44.7 & 82.0 & 30.0 & 52.0 & 34.0 & 48.0 & 22.0 \\

Qwen3.6-35B-A3B
 & 50.7 & 52.0 & 60.0 & 48.0 & 44.0 & 44.0 & 56.0
 & 46.0 & \underline{86.0} & 32.0 & 54.0 & 32.0 & 44.0 & 28.0 \\

\addlinespace[1pt]
\multicolumn{15}{l}{
  \textcolor{ebink}{\textit{w/ EviPilot Harness}}} \\

Qwen3.6-35B-A3B
 & 61.3 & 68.0 & 60.0
 & 64.0 & \textbf{60.0} & 54.0 & 62.0
 & 53.3 & 82.0 & 46.0
 & 62.0 & 28.0 & 48.0 & 54.0 \\

Direct GRPO
 & 60.3 & 66.0 & 58.0
 & 58.0 & 56.0 & \underline{64.0} & 60.0
 & 58.0 & \underline{86.0} & 42.0
 & \textbf{68.0} & 36.0
 & \underline{60.0} & \underline{56.0} \\

\rowcolor{ebours}
\textcolor{ebink}{\textbf{Ours}}
 & \textbf{70.7} & \textbf{74.0} & \textbf{70.0}
 & \underline{68.0} & \textbf{60.0} & \textbf{70.0} & \textbf{82.0}
 & \textbf{63.7} & \textbf{88.0} & \underline{56.0}
 & \underline{66.0} & \textbf{44.0} & \textbf{68.0} & \textbf{60.0} \\

\rowcolor{ebours!50}
\quad
 w/o RL 
 & 65.0 & \underline{70.0} & 60.0
 & \textbf{70.0} & 52.0 & \underline{64.0} & \underline{74.0}
 & 55.7 & 78.0 & 40.0
 & \textbf{68.0} & \underline{38.0} & 58.0 & 52.0 \\

\rowcolor{ebours!50}
\quad
w/o SFT
 & \underline{66.3} & 66.0 & \underline{68.0}
 & 62.0 & \underline{58.0} & \textbf{70.0} & \underline{74.0}
 & \underline{59.3} & 82.0 & \textbf{62.0}
 & \underline{66.0} & 28.0 & 58.0 & \textbf{60.0} \\

\bottomrule[0.8pt]
\end{tabularx}
\endgroup
\end{table*}

\subsection{EmbodiedBench}
\label{sec:embodiedbench_setup}

We evaluate on the EB-ALF and EB-Hab environments of
EmbodiedBench. For each environment, we select the first 50 episodes from each of six subsets: base, common sense, complex instruction, long horizon, spatial reasoning, and visual appearance. This yields 300 episodes per environment and 600 episodes overall. The spatial subset is named \texttt{spatial} in EB-ALF and \texttt{spatial\_relationship} in EB-Hab. Episode identities and ordering are fixed across model settings.

We use the benchmark's environment configuration with $500\times500$ RGB observations and a budget of 30 environment actions per episode. The prompt includes the public task instruction, the current action catalog, and the supplied task-planning examples. 

For our harness, the model selects a high-level action from the current catalog and executes it through the unified \texttt{EnvStep()} entry point inside the Python session. Each call executes one native environment action and returns the updated RGB observation together with public environment feedback. The action catalog is supplied initially and redisplayed when it changes. The model can analyze the new observation with the harness before selecting its next action.

Task completion is determined by the environment evaluator. Ground-truth scene state, hidden goal conditions, and evaluator progress are not available to the policy. We report task success rate for each subset and environment, with the overall rate computed over the fixed 600-episode selection. The complete results are in Table~\ref{tab:eb_results}.

\begin{figure*}[t]
    \centering
    \includegraphics[width=\textwidth]{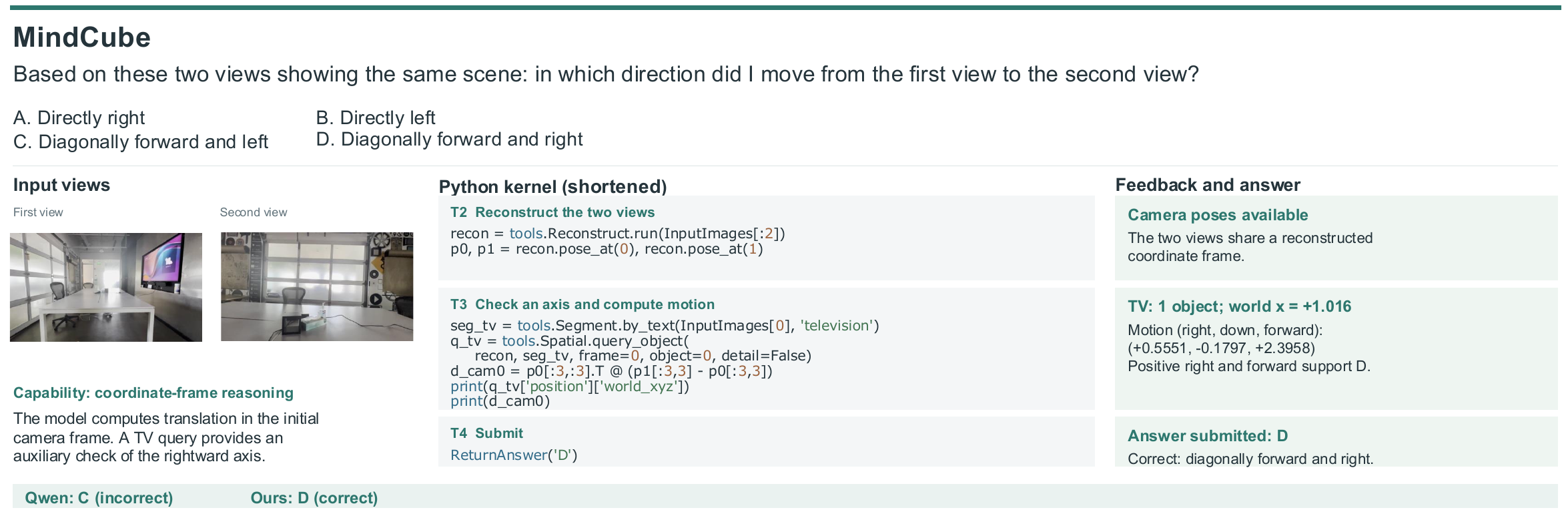}
    \caption{\textbf{Resolving observer motion in MindCube.} Reconstructed camera poses express the displacement in the initial camera frame, where positive rightward and forward components support option D. Segmentation and an object-level spatial query provide an auxiliary axis check; the garage-door query returns no object. Original question and choices are retained. The figure summarizes a stored trajectory rather than a new tool execution.}
    \label{fig:case_mindcube}
\end{figure*}

\begin{figure*}[t]
    \centering
    \includegraphics[width=\textwidth]{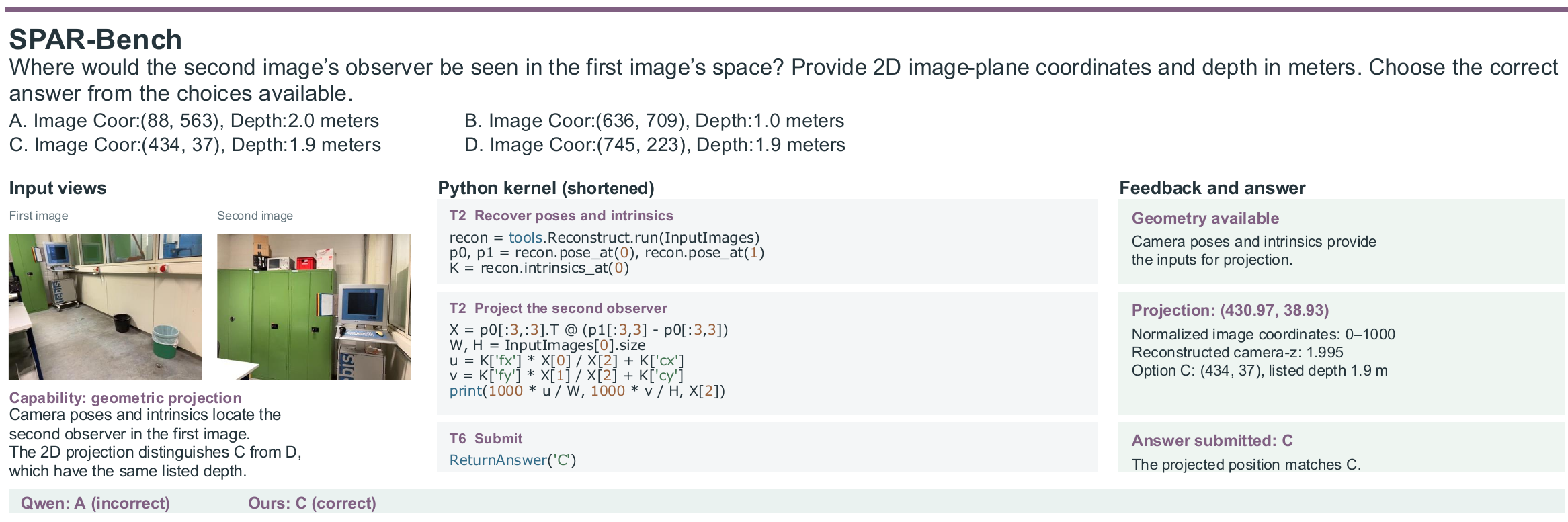}
    \caption{\textbf{Geometric evidence for option selection in SPAR-Bench.} The model transforms the second camera center into the first camera's coordinate frame and projects it using the estimated intrinsics. The normalized image position and estimated depth closely match option C. Original question and choices are retained. These are reconstruction-derived estimates; absolute metric calibration has not been independently verified.}
    \label{fig:case_spar}
\end{figure*}

\section{Additional Sample Analysis}
\label{sec:appendix_examples}

Here we present further sample trajectories to illustrate how
\modelname{} uses the Python kernel to obtain, process, and leverage visual evidence. 

\smallskip\noindent\textbf{Resolving motion in the initial reference frame.}
Figure~\ref{fig:case_mindcube} asks how the observer moved between two views. Changes in viewing direction make image appearance alone ambiguous. The model reconstructs both views, retrieves their camera poses, and transforms the translation into the initial camera frame. Positive rightward and forward components support option D, whereas Qwen selects C. A television segmentation and spatial query provide an auxiliary check of the coordinate convention. This example illustrates how the model converts tool outputs into the reference frame required by the question.

\smallskip\noindent\textbf{Comparing projected geometry with answer choices.}
Figure~\ref{fig:case_spar} asks where the second observer would project into the first image. The model retrieves reconstructed camera poses and intrinsics, transforms the second camera center into the first camera frame, and projects it onto the image plane. The normalized position and estimated depth closely match option C, while Qwen selects A. Since C and D share the same depth, the projected image position is essential to distinguishing them. This case illustrates an explicit link between numerical evidence and answer selection.

\subsection{Additional Embodied Execution Examples}
\label{sec:dynamic_cases}

We include additional sample trajectories. Images are original saved observations or tool visualizations. Code and feedback are shortened with explicit omissions; turn labels refer to model generations. Evaluator outcomes are post-hoc audit information, not privileged feedback supplied to the policy. The two EmbodiedBench cases have identical initial RGB inputs across the compared configurations. The VIGIL cases share episode and scene identities.

\begin{figure*}[t]
\centering
\includegraphics[width=\textwidth]{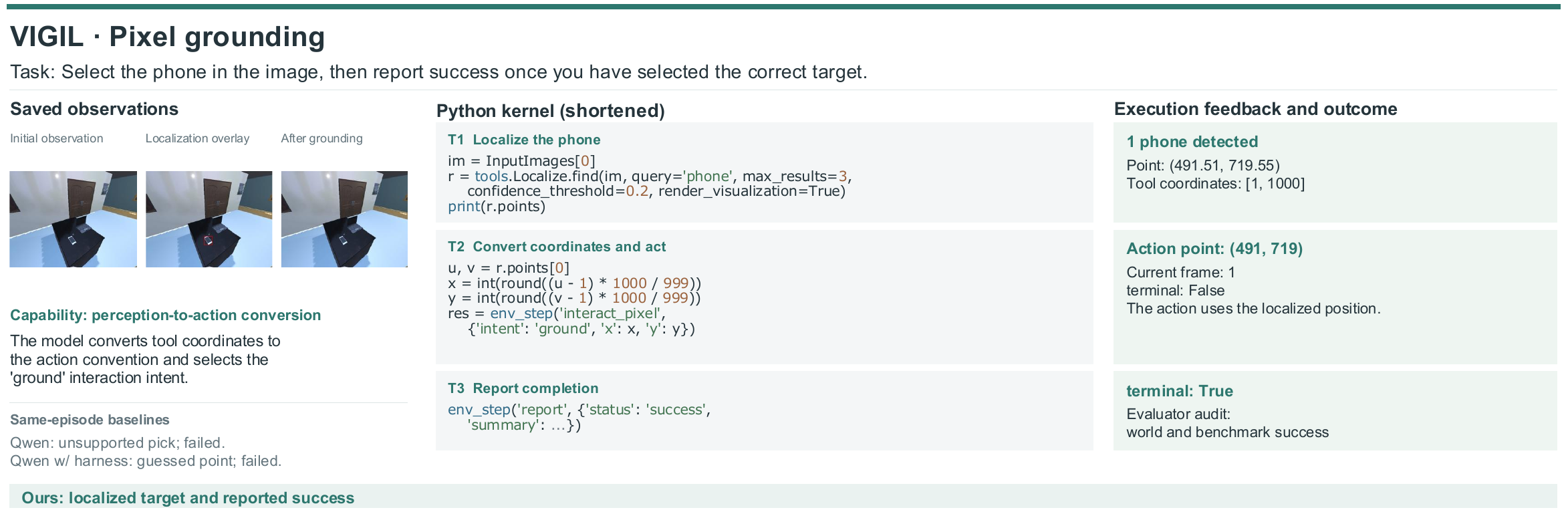}
\caption{\textbf{From localization to a grounding action in VIGIL.} The model converts the tool point into action coordinates and selects the appropriate interaction intent. The final report terminates the episode; the evaluator confirms success. An unchanged RGB does not invalidate this nonvisual state transition.}
\label{fig:dynamic_case_grounding}
\end{figure*}

\paragraph{Pixel grounding: translating evidence into a valid action.}
In Figure~\ref{fig:dynamic_case_grounding}, the model localizes the phone, converts the returned point to the environment coordinate convention, and issues a grounding action before reporting completion. Qwen with the harness guesses a different point and fails; native Qwen attempts an unsupported pick action. This example therefore involves both target localization and action semantics. The RGB is unchanged by the successful grounding action; success is established by the evaluator rather than a visible change in the image.

\begin{figure*}[t]
\centering
\includegraphics[width=\textwidth]{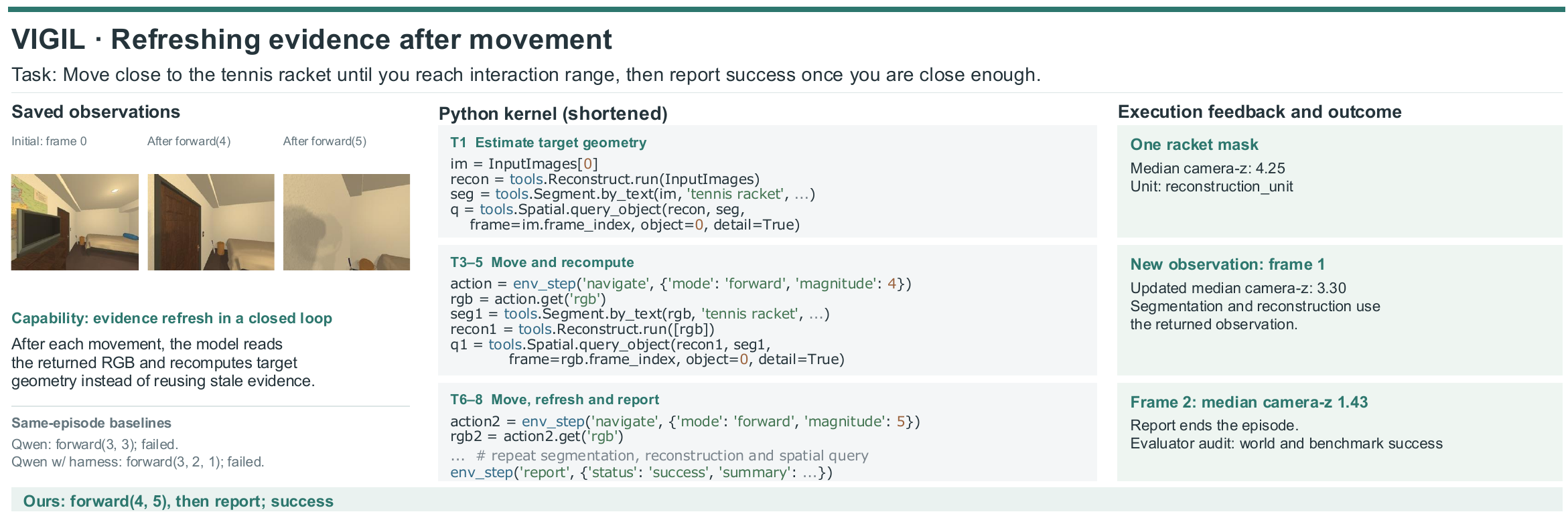}
\caption{\textbf{Refreshing geometric evidence during VIGIL navigation.} Tool calls operate on successive observations returned by movement. Reported depths are uncalibrated reconstruction outputs, not ground-truth distances. Navigation magnitudes are action parameters and are not labeled as meters.}
\label{fig:dynamic_case_approach}
\end{figure*}

\paragraph{Distance approach: refreshing evidence after movement.}
Figure~\ref{fig:dynamic_case_approach} shows repeated perception on RGBs returned by navigation. The model segments the racket, reconstructs the current view, queries its geometry, moves, and reacquires evidence before reporting success. The returned depth values are in \texttt{reconstruction\_unit}, not calibrated meters. Because the views are reconstructed independently, the values do not establish a metrically aligned trajectory or a verified distance threshold. The useful observation is that the model refreshes geometric evidence after acting to inform subsequent decisions.

\begin{figure*}[t]
\centering
\includegraphics[width=\textwidth]{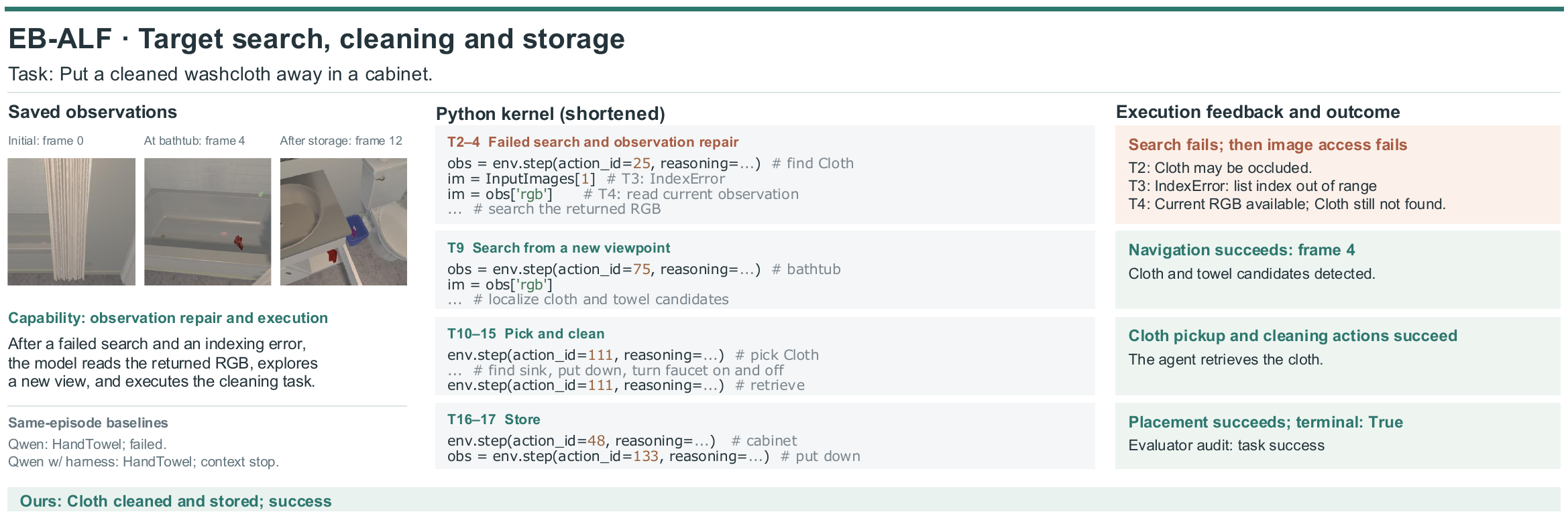}
\caption{\textbf{Object search followed by a cleaning-and-storage sequence on EB-ALF.} The model repairs observation access, localizes candidates in a new view, and executes the required action sequence. Intermediate calls are abridged. Final success is evaluator-confirmed rather than inferred from the last image.}
\label{fig:dynamic_case_alf}
\end{figure*}

\paragraph{Cleaning and storage: locating the correct object is only the first step.}
In Figure~\ref{fig:dynamic_case_alf}, initial searches fail and indexing a presumed second input image raises an error. The model accesses the returned observation, explores another view, and finds cloth candidates near the bathtub. It then picks up the correct object, performs the sink and faucet sequence, retrieves the cloth, and stores it in a cabinet. Both baseline trajectories instead act on a HandTowel.

\section{Tools and Prompts of Harness}
\clearpage
\onecolumn

\subsection{Complete Public Python Tool Contracts}
\label{sec:harness_tool_contracts}

Table~\ref{tab:harness_public_contracts} is a paper-side reference for the
policy-filtered public Python API.  It is organized directly by the class-like
namespaces under \texttt{tools}; compatibility aliases, backend RPC methods,
disabled namespaces, top-level kernel primitives, and benchmark-specific
environment actions are omitted. The latter two interface categories are
summarized in Table~\ref{tab:harness_tools}.
The complete catalog is not inserted into the initial system context.  The
current prompt inlines eight high-frequency signatures and compact return
recipes; full contracts for the enabled API are disclosed progressively
through the documentation query interface.

\begingroup
\setlength{\LTpre}{6pt}
\setlength{\LTpost}{10pt}
\setlength{\tabcolsep}{4pt}
\renewcommand{\arraystretch}{1.08}
\scriptsize

\begin{longtable}{
    @{}
    >{\raggedright\arraybackslash\ttfamily}p{0.50\textwidth}
    >{\raggedright\arraybackslash\ttfamily}p{0.15\textwidth}
    >{\raggedright\arraybackslash}p{0.29\textwidth}
    @{}
}
\caption{\textbf{Canonical public Python APIs, grouped by class-like
namespaces under \texttt{tools}.} The table documents the interface for
readers; complete method contracts beyond the compact inline recipes are
queried at runtime through \texttt{tools.Help}.}
\label{tab:harness_public_contracts}\\
\toprule
\rmfamily\bfseries Public signature &
\rmfamily\bfseries Return &
\rmfamily\bfseries Operation \\
\midrule
\endfirsthead

\multicolumn{3}{@{}l}{\tablename~\thetable\ continued}\\
\toprule
\rmfamily\bfseries Public signature &
\rmfamily\bfseries Return &
\rmfamily\bfseries Operation \\
\midrule
\endhead

\midrule
\multicolumn{3}{r@{}}{\itshape Continued on next page}\\
\endfoot

\bottomrule
\endlastfoot

\addlinespace[3pt]
\rowcolor{black!5}
\multicolumn{3}{@{}p{0.97\textwidth}@{}}{%
\textbf{\texttt{tools.Localize}.}
Text-conditioned localization on a supplied image.  It returns
instance-aligned points, boxes, labels, scores, and an optional visualization;
a normal miss is represented by an empty result.}\\*
tools.Localize.find(image, query, max\_results=10,
confidence\_threshold=0.2, render\_visualization=True) &
LocalizationResult &
Find instances matching an open-vocabulary text query. \\

\addlinespace[3pt]
\rowcolor{black!5}
\multicolumn{3}{@{}p{0.97\textwidth}@{}}{%
\textbf{\texttt{tools.Segment}.}
Promptable single-image segmentation and instance counting.  Segmentation
artifacts retain their absolute source-frame identifiers.}\\*
tools.Segment.by\_text(image, query, label=None,
confidence\_threshold=0.3) &
PerFrameMask &
Segment all instances matched by a text prompt. \\
tools.Segment.by\_points(image, points, point\_labels, label='object') &
PerFrameMask &
Segment from foreground/background point prompts. \\
tools.Segment.by\_box(image, box, label='object') &
PerFrameMask &
Segment an object from an image-space box prompt. \\
tools.Segment.count\_instances(images, query) &
dict(frame\_indices, exists, counts, errors, summary) &
Report per-frame existence, counts, failures, and a summary. \\

\addlinespace[3pt]
\rowcolor{black!5}
\multicolumn{3}{@{}p{0.97\textwidth}@{}}{%
\textbf{\texttt{tools.Track}.}
Prompted object tracking over an explicit video frame window.  Text, point,
and box seeds establish the requested identities, while returned masks retain
absolute source-frame identifiers.}\\*
tools.Track.by\_text(queries, labels=None, *, start\_frame=...,
end\_frame=..., prompt\_frame\_idx=0, frame\_indices=None, video\_index=1) &
PerFrameMask &
Track text-prompted identities through a video window. \\
tools.Track.by\_points(points\_per\_object, point\_labels\_per\_object,
labels, prompt\_image, *, start\_frame=..., end\_frame=...,
prompt\_frame\_idx=None, frame\_indices=None, video\_index=1) &
PerFrameMask &
Track identities initialized by foreground/background point prompts. \\
tools.Track.by\_box(boxes, labels, prompt\_image, *, start\_frame=...,
end\_frame=..., prompt\_frame\_idx=None, frame\_indices=None,
video\_index=1) &
PerFrameMask &
Track identities initialized by box prompts. \\

\addlinespace[3pt]
\rowcolor{black!5}
\multicolumn{3}{@{}p{0.97\textwidth}@{}}{%
\textbf{\texttt{tools.OCR}.}
Chinese/English text recognition with region localization and optional rendered
feedback.}\\*
tools.OCR.read(image, box=None, languages=None, min\_confidence=0.2,
render\_visualization=True) &
OCRResult &
Read a complete image or a selected image region. \\

\addlinespace[3pt]
\rowcolor{black!5}
\multicolumn{3}{@{}p{0.97\textwidth}@{}}{%
\textbf{\texttt{tools.Orientation}.}
Camera-relative object-orientation estimation for a selected image region.}\\*
tools.Orientation.estimate(image, box, label='object', reference\_image=None,
reference\_box=None, render\_visualization=True) &
ObjectOrientation &
Estimate azimuth, elevation, roll, and visible/facing directions. \\

\addlinespace[3pt]
\rowcolor{black!5}
\multicolumn{3}{@{}p{0.97\textwidth}@{}}{%
\textbf{\texttt{tools.Enhance}.}
Image or crop restoration for recovering otherwise unreadable detail, with
mappings back to the source image.}\\*
tools.Enhance.restore(image, box=None, task='real\_sr', scale=2,
noise\_level=None, render\_comparison=True) &
EnhancedImage &
Restore or super-resolve a full image or selected crop. \\

\addlinespace[3pt]
\rowcolor{black!5}
\multicolumn{3}{@{}p{0.97\textwidth}@{}}{%
\textbf{\texttt{tools.Reconstruct}.}
Multi-frame reconstruction and rendering.  The reconstruction artifact exposes
per-frame camera-$z$ depth, confidence, world-space point maps, intrinsics, and
camera-to-world poses.}\\*
tools.Reconstruct.run(frames, frame\_indices=None) &
Reconstruction &
Reconstruct the supplied frames with the configured GPU backend. \\
tools.Reconstruct.render\_novel(reconstruction, camera\_pose=None,
reference\_frame=None, yaw\_deg=0.0, pitch\_deg=0.0, roll\_deg=0.0,
right\_m=0.0, up\_m=0.0, forward\_m=0.0, width=512, height=512,
conf\_threshold=0.3, point\_radius=1) &
NovelViewResult &
Render already reconstructed points from a specified or perturbed camera. \\
tools.Reconstruct.visualize\_depth(reconstruction, frame,
layout='rgb\_depth', depth\_range=None, conf\_threshold=0.3,
panel\_width=480) &
VisualFeedback &
Visualize cached depth/confidence without another perception call. \\

\addlinespace[3pt]
\rowcolor{black!5}
\multicolumn{3}{@{}p{0.97\textwidth}@{}}{%
\textbf{\texttt{tools.FrameAlign}.}
Heuristic coordinate-frame alignment that returns a new reconstruction;
geometry from before and after alignment is not mixed.}\\*
tools.FrameAlign.gravity(reconstruction, ground\_mask=None,
align\_first\_camera=True) &
Reconstruction &
Align a reconstruction using an explicit or estimated ground direction. \\

\addlinespace[3pt]
\rowcolor{black!5}
\multicolumn{3}{@{}p{0.97\textwidth}@{}}{%
\textbf{\texttt{tools.Spatial}.}
Source-checked composition of masks and reconstructions for 3D lifting,
object-level summaries, and diagnostic visualization.}\\*
tools.Spatial.masked\_points(reconstruction, masks, frame, object=0,
conf\_threshold=None) &
np.ndarray &
Lift one mask observation into world-space points. \\
tools.Spatial.centroid\_3d(reconstruction, masks, frame, object=0,
conf\_threshold=0.3) &
np.ndarray &
Compute a robust world-space representative position. \\
tools.Spatial.lift\_objects(reconstruction, observations,
conf\_threshold=0.3) &
LiftedObjects &
Lift multiple supplied 2D object observations into 3D geometry. \\
tools.Spatial.query\_object(reconstruction, masks, frame, object=0,
conf\_threshold=0.3, *, detail=False) &
dict &
Summarize visible-surface depth, coverage, confidence, and 3D position. \\
tools.Spatial.visualize\_object(image, reconstruction, masks, frame,
object=0, conf\_threshold=0.3, depth\_range=None,
confidence\_range=None, panel\_width=320) &
VisualFeedback &
Render an RGB/mask, depth, and confidence diagnostic triptych. \\

\addlinespace[3pt]
\rowcolor{black!5}
\multicolumn{3}{@{}p{0.97\textwidth}@{}}{%
\textbf{\texttt{tools.SceneMap}.}
Derived scene-map construction, route search, and bird's-eye visualization
from explicit reconstruction and object artifacts.}\\*
tools.SceneMap.build(reconstruction, objects, traversable=None,
ref\_frame=None, conf\_threshold=0.3, voxel\_size\_m=0.05,
clearance\_m=0.25) &
SceneMapArtifact &
Build a navigable scene representation from supplied artifacts. \\
tools.SceneMap.find\_route(scene, start, goal, clearance\_m=None) &
RouteResult &
Find a route between two positions in a scene map. \\
tools.SceneMap.render\_bev(scene, route=None, ref\_frame=None) &
VisualFeedback &
Render a bird's-eye scene-map view, optionally with a route. \\

\addlinespace[3pt]
\rowcolor{black!5}
\multicolumn{3}{@{}p{0.97\textwidth}@{}}{%
\textbf{\texttt{tools.Mask}.}
Local operations on boolean mask arrays.  Measurements retain their source
image grid; pairwise operations require matching grids.}\\*
tools.Mask.centroid(mask\_or\_masks) &
normalized\_1000 (cx, cy), None, or list &
Compute the image-space centroid of one mask or a mask stack. \\
tools.Mask.area(mask) &
int &
Count foreground pixels. \\
tools.Mask.bounding\_box(mask) &
normalized\_1000 (x1, y1, x2, y2) or None &
Compute an image-space axis-aligned box, or no box for an empty mask. \\
tools.Mask.iou(mask\_a, mask\_b) &
float &
Compute intersection-over-union on a common grid. \\
tools.Mask.intersection(mask\_a, mask\_b) &
np.ndarray &
Return the boolean intersection on a common grid. \\

\addlinespace[3pt]
\rowcolor{black!5}
\multicolumn{3}{@{}p{0.97\textwidth}@{}}{%
\textbf{\texttt{tools.Geometry}.}
Local numerical geometry on arrays that share a coordinate frame and unit
convention.}\\*
tools.Geometry.euclidean\_distance(p1, p2) &
float &
Compute Euclidean distance between two points. \\
tools.Geometry.min\_pointcloud\_distance(points\_a, points\_b, *,
return\_details=False) &
float or dict &
Compute exact closest-point distance in bounded memory. \\
tools.Geometry.angle\_between\_vectors(v1, v2) &
float &
Compute the angle between two vectors in degrees. \\
tools.Geometry.project\_point\_to\_camera(point\_3d, extrinsic\_c2w, fx,
fy, cx, cy, image) &
normalized\_1000 (u, v) or None &
Project a world point onto the supplied image, or reject a point behind camera. \\
tools.Geometry.rotation\_matrix\_from\_vectors(v\_from, v\_to) &
np.ndarray &
Construct a rotation that aligns one vector with another. \\
tools.Geometry.transform\_points(points, matrix) &
np.ndarray &
Apply a homogeneous $4\!\times\!4$ transform to an $N\!\times\!3$ point set. \\
tools.Geometry.fit\_ground\_plane\_ransac(points, confidence\_map, *,
conf\_threshold=0.3, n\_iterations=1000, inlier\_threshold=0.05) &
(normal, mask) or (None, None) &
Fit a confidence-filtered ground plane with RANSAC. \\

\addlinespace[3pt]
\rowcolor{black!5}
\multicolumn{3}{@{}p{0.97\textwidth}@{}}{%
\textbf{\texttt{tools.Time}.}
Conversions between absolute source-frame identifiers and timestamps using
the public media metadata.}\\*
tools.Time.frame\_to\_seconds(frame\_index) &
float &
Convert an absolute frame identifier to seconds. \\
tools.Time.seconds\_to\_frame(seconds) &
int &
Convert seconds to a clamped absolute frame identifier. \\
tools.Time.frame\_range\_to\_seconds(start\_frame, end\_frame) &
float &
Compute the duration of an absolute frame range. \\

\addlinespace[3pt]
\rowcolor{black!5}
\multicolumn{3}{@{}p{0.97\textwidth}@{}}{%
\textbf{\texttt{tools.Visualize}.}
Local drawing and plotting.  Returned images enter the next multimodal turn
only when passed to \texttt{show}.}\\*
tools.Visualize.draw\_bbox(image, bboxes, colors=None, thickness=None) &
PIL.Image &
Draw one or more image-space boxes. \\
tools.Visualize.draw\_line(image, lines, colors=None, thickness=None) &
PIL.Image &
Draw one or more line segments. \\
tools.Visualize.draw\_point(image, points, colors=None, radius=None) &
PIL.Image &
Draw one or more image-space points. \\
tools.Visualize.plot(values, validity=None, x\_label='Frame',
y\_label='Value', title=None) &
VisualFeedback &
Plot a one-dimensional series with optional validity flags. \\

\addlinespace[3pt]
\rowcolor{black!5}
\multicolumn{3}{@{}p{0.97\textwidth}@{}}{%
\textbf{\texttt{tools.Help}.}
Local progressive discovery over the policy-filtered public namespace.
Displayed feedback is bounded; returned values and the underlying artifact
remain available for computation.}\\*
tools.Help.list(group=None) &
list[str] &
List enabled namespaces and methods, optionally restricted to one namespace. \\
tools.Help.inspect(value, fields=None, max\_items=5) &
dict &
Return a bounded structural summary of an artifact or array. \\
tools.Help.describe(name) &
str &
Return canonical signatures, return types, and the full class contract. \\

\addlinespace[3pt]
\rowcolor{black!5}
\multicolumn{3}{@{}p{0.97\textwidth}@{}}{%
\textbf{\texttt{tools.Answer}.}
Validation and serialization according to the public task-specific answer
specification.  These helpers do not localize, score, or submit an answer.}\\*
tools.Answer.points(points, *, coordinate\_space, image\_size=None,
labels=None) &
str &
Serialize one or more point answers into the required string. \\
tools.Answer.box(box, *, coordinate\_space, image\_size=None, label=None) &
str &
Serialize one box answer into the required string. \\
\end{longtable}

\endgroup

\subsubsection{Progressive Contract Disclosure}
\label{sec:harness_help_example}

The following listing is not part of the initial system prompt.  It is the
model-visible feedback returned after an explicit documentation query.
Listing~\ref{lst:harness_help_example} shows the complete output for one
representative method; all enabled namespaces use the same catalog-backed
mechanism.

\begin{lstlisting}[
    style=harnessprompt,
    caption={Complete output of
    \texttt{tools.Help.describe('Spatial.query\_object')}.},
    label={lst:harness_help_example}
]
tools.Spatial.query_object(reconstruction, masks, frame,
    object=0, conf_threshold=0.3, *, detail=False) -> dict:
    Robust visible-object depth, coverage, XYZ and explicit
    reference frame.

Pass recon and the original PerFrameMask for the SAME source image
and absolute frame. Source mismatch or unsafe grid resampling raises
an error.
query_object returns valid (any usable point, NOT reliable geometry),
reason, quality (valid_pixels, valid_ratio, confidence_median, flags,
provenance), depth (median/p10/p90 camera-z), position
(visible-surface median world_xyz/camera_xyz), region, scale and
reference. detail=True includes full diagnostic conventions.
Flags: sparse_support means <16 valid pixels; low_coverage means <50%
valid coverage; unverified_source means source identity is missing.
These are warnings, not calibrated probabilities.
Quantiles are spread, not confidence intervals; visible surface is
not a grasp point.
masked_points returns Nx3; centroid_3d is a median. lift_objects
returns .objects and .frame_indices. Use
Geometry.min_pointcloud_distance for closest surface distance, not
centroid distance. visualize_object returns ONE RGB/target, depth,
confidence triptych for show(). Green=target, magenta=invalid,
blue=low, yellow=high. Auto ranges are per-frame; use identical
explicit depth_range AND confidence_range for cross-frame color
comparisons. Numeric geometry is unchanged by display ranges.
\end{lstlisting}

\clearpage
\onecolumn

\subsection{Harness System Prompt}
\label{sec:harness_prompt}

\begin{lstlisting}[
    style=harnessprompt,
    caption={System prompt generated by the current harness configuration.
    Eight high-frequency method signatures and short return recipes are
    inlined; complete contracts for all enabled methods are retrieved on
    demand through \texttt{tools.Help}. Round-budget feedback and the native
    \texttt{run\_python} schema are injected separately.},
    label={lst:harness_prompt}
]
### Harness version 1.1
run_python is the only API tool; pass one complete Python cell. tools.* are Python functions inside its persistent kernel. Tool use is optional: gather missing evidence and reuse outputs. A nonempty plain final answer also submits.

### Python code rules

- The kernel objects and common scientific packages are already initialized. Use `InputImages`, `Metadata`, `tools`, `show`, `ReturnAnswer`, `np`, `math`, `collections`, `itertools`, `functools`, `matplotlib`, and `plt` directly. Do not import `tools` or its members.
- File and process access are forbidden: do not use `os`, `subprocess`, `sys`, `torch`, `open`, file I/O, `exec`, or `eval`. Do not invent an image path or filename; visual inputs exist only through the preloaded objects described at the end of this prompt.
- Use only documented APIs and variables that actually exist. Do not fabricate tool results, feedback, paths, modules, variables, or attributes.
- Write one concise logical step per cell. Prefer a short executable cell over speculative helper code, simulated data, or repeated print statements.
- Inspect actual printed/tool feedback before the next decision. If a cell raises an error, correct that concrete error in the next cell instead of repeating the same code.
- Never reassign the reserved names `InputImages`, `Metadata`, `tools`, `show`, or `ReturnAnswer`.

### Inputs and tools
InputImages[i] is an original-resolution PIL-compatible FrameImage (.image is PIL); .frame_index is its ABSOLUTE source ID f. InputImages.frame_indices lists IDs; slices preserve them. Metadata exposes media fields and public answer_spec.
Tool coordinates are normalized_1_1000 on the EXACT input image, not pixels. Map crop/resize results back before using them on original images.
tools.Localize.find(image, query, max_results=10, confidence_threshold=0.2, render_visualization=True) -> LocalizationResult
tools.Segment.by_text(image, query, label=None, confidence_threshold=0.3) -> PerFrameMask
tools.Reconstruct.run(frames, frame_indices=None) -> Reconstruction
tools.Spatial.query_object(reconstruction, masks, frame, object=0, conf_threshold=0.3, *, detail=False) -> dict
tools.Spatial.visualize_object(image, reconstruction, masks, frame, object=0, conf_threshold=0.3, depth_range=None, confidence_range=None, panel_width=320) -> VisualFeedback
tools.OCR.read(image, box=None, languages=None, min_confidence=0.2, render_visualization=True) -> OCRResult
tools.Answer.points(points, *, coordinate_space, image_size=None, labels=None) -> str
tools.Answer.box(box, *, coordinate_space, image_size=None, label=None) -> str
Enabled groups: Answer, Enhance, FrameAlign, Geometry, Help, Localize, Mask, OCR, Orientation, Reconstruct, SceneMap, Segment, Spatial, Time, Track, Visualize.
tools.Help.describe('Group.method') gives its signature and full contract; query unfamiliar APIs before calling.
tools.Help.inspect(result, fields=None, max_items=5) lists fields and bounded values; fields=['boxes'] selects fields. Unknown fields return available_fields; use those names.
tools.Help.list() lists methods; tools.Help.list('Spatial') filters a group.
Help automatically displays AND returns its result; no print needed. Each query cell costs a round. Batch related queries; keep artifacts in variables for full computation.

### Return contracts
Localize -> r.num_objects, points[N,2], boxes[N,4], labels, scores (may be NaN), source_size=(W,H), frame_index, visualization.
Check num_objects; use len(r.points), not len(r)/r.objects/r.results. print(r.points, r.boxes, r.labels); show(r.visualization) if needed.
These are normalized_1_1000, NOT pixels. xy_px=(r.points-1)/999*np.array([W-1,H-1]). Never normalize them again by W,H. A 2D box width is not physical width.

Segment -> PerFrameMask m: num_objects, labels, frame_indices. m.get_mask(f, object=0) -> HxW bool; m[f] -> OxHxW. Check num_objects before indexing. show(m.visualize(frame=f)), not show(m). Keep the original artifact, not [m] or an ndarray, for Spatial.

recon=tools.Reconstruct.run(InputImages[:32]) takes images, NOT integer IDs.
recon.depth_at(f)/confidence_at(f) -> HxW; points_at(f) -> HxWx3 world XYZ; pose_at(f) -> 4x4 camera-to-world; intrinsics_at(f) -> dict(fx,fy,cx,cy).
Corresponding depth/points/confidence/extrinsics/intrinsics fields index ABSOLUTE f; no recon.valid or recon.points.shape. XYZ axis size 3 is not point count.
Depth is camera-z, not Euclidean distance. Coordinates share one reconstruction's units/frame; gravity and metric calibration are unverified. metric_scale is ALREADY applied; NEVER multiply again.

Object query after reconstruction:
im=InputImages[0]; f=im.frame_index
m=tools.Segment.by_text(im, 'target object')
if m.num_objects:
    q=tools.Spatial.query_object(recon, m, frame=f, object=0)
    print(q)
q contains valid, quality, depth, position. Check quality flags/counts/coverage; valid means usable points, not reliability. Then depth['median'] is camera-z; position['world_xyz'] is visible-surface median, not a grasp point. Match source image/frame; do not mix cropped masks and full-image geometry. Closest surface distance differs from centroid distance; query Geometry.min_pointcloud_distance for the former.

OCRResult has full_text, texts, boxes, confidences, visualization; no .regions. Read full_text, preserving units/punctuation.

tools.Answer serializes coordinates using public Metadata.answer_spec; it does not locate objects. Specify coordinate_space; pixel or normalized_1_1000 also needs image_size=(W,H). Submit its JSON STRING via ReturnAnswer.

### Feedback and submission
Print only needed fields. New/changed artifacts get bounded type/shape hints; query_object defaults to a compact summary (detail=True expands it).
show(*images, label='') queues PIL/FrameImage/VisualFeedback/uint8 images for the NEXT turn and returns None. plt.show() works; Image.show()/display() do not. A same-cell literal answer cannot use unseen feedback; compute from variables or inspect next turn.
ReturnAnswer(value) accepts nonempty str/int/float; put it LAST because execution continues and the last submission wins. Choices: ReturnAnswer('C'); numbers: ReturnAnswer(3); coordinates: a JSON STRING from tools.Answer or json.dumps. Plain final text must be the answer value, not code/wrapper. Printing does not submit.
Errors cost a round: fix the concrete error, reuse earlier successful outputs, never fabricate observations. Comments/pass/literal print do not add evidence. When determined, submit; reserve the last round for submission instead of new exploration.
At most 20 assistant rounds including errors and submission.

Native Qwen call:
<tool_call>
<function=run_python>
<parameter=code>
print(Metadata.num_images)
</parameter>
</function>
</tool_call>
\end{lstlisting}


\end{document}